\documentclass[referee,sn-basic]{sn-jnl}

\usepackage{amsmath}
\usepackage{amsfonts}
\usepackage{amsthm}

\usepackage{mathrsfs}               

\usepackage{graphicx}
\usepackage{booktabs}          
\usepackage{multirow}          
\usepackage{rotating}          
\usepackage{xcolor}            
\usepackage{colortbl}          
\usepackage{tabularx}          
\usepackage{listings}          

\usepackage[table]{xcolor}
\usepackage{pifont}
\colorlet{heat}{red}   

\usepackage{array}
\usepackage{longtable}

\usepackage{makecell}
\usepackage{eurosym}

\usepackage{lmodern}           
\usepackage{microtype}         
\usepackage{csquotes}          

\usepackage{geometry}
\usepackage{enumitem}          

\usepackage{nameref}
\usepackage{xurl}              
\usepackage{pdflscape}

\usepackage{amssymb}

\usepackage{pifont}

\newcommand{\tableheader}[1]{\textbf{#1}} 

\definecolor{heat}{RGB}{150,200,235}

\renewcommand{\arraystretch}{1.3}              

\usepackage[justification=centering, font=small, labelfont=bf,
           format=hang, margin=10pt]{caption}
\usepackage{subcaption}        
\newcount\driftbarcat
\driftbarcat=\catcode`\|
\catcode`\|=12\relax

\makeatletter
\renewcommand\tableofcontents{%
  \@starttoc{toc}%
}
\makeatother

\begin{document}


\title[A Drift Taxonomy]{A Unified Taxonomy and Systematic Analysis of Drift Detection Tools}

\author*[1]{\fnm{Lisana} \sur{Berberi}}\email{lisana.berberi@kit.edu}
\author*[1,6]{\fnm{Borja} \sur{Esteban Sanchis}}\email{borja.sanchis@kit.edu}
\author[1]{\fnm{Valentin} \sur{Kozlov}}\email{valentin.kozlov@kit.edu}
\author[1]{\fnm{Khadijeh} \sur{Alibabaei}}\email{khadijeh.alibabaei@kit.edu}
\author[1]{\fnm{Leonhard} \sur{Duda}}\email{leonhard.duda@kit.edu}
\author[4]{\fnm{Giang} \sur{Nguyen}}\email{giang.nguyen@stuba.sk}
\author[2]{\fnm{Judith} \sur{S\'ainz-Pardo D\'iaz}}\email{sainzpardo@ifca.unican.es}
\author[2]{\fnm{Ignacio} \sur{Heredia Cach\'a}}\email{iheredia@ifca.unican.es}
\author[5]{\fnm{Germ\'an} \sur{Molt\'o}}\email{gmolto@dsic.upv.es}
\author[5]{\fnm{Amanda} \sur{Calatrava}}\email{amcaar@i3m.upv.es}
\author[3]{\fnm{Viet} \sur{Tran}}\email{viet.tran@savba.sk}

\author[2]{\fnm{\'Alvaro} \sur{L\'opez Garc\'ia}}\email{aloga@ifca.unican.es}

\affil*[1]{\orgdiv{Scientific Computing Center (SCC)},
      \orgname{Karlsruhe Institute of Technology (KIT)},
      \orgaddress{\city{Karlsruhe}, \country{Germany}}}

\affil[2]{\orgdiv{Instituto de Física de Cantabria (IFCA)},
      \orgname{CSIC-UC}}

\affil[3]{\orgdiv{Institute of Informatics},
      \orgname{Slovak Academy of Sciences (IISAS)}}

\affil[4]{\orgdiv{Faculty of Informatics and Information Technologies},
      \orgname{Slovak University of Technology in Bratislava (FIIT STU)}}

\affil[5]{\orgdiv{Instituto de Instrumentación para Imagen Molecular (I3M), Centro Mixto CSIC —}
      \orgname{Universitat Politècnica de València (UPV)}}

\affil[6]{\orgname{Omterra Global GmbH \& Co. KG, }
       \country{Germany}}

\abstract{%
      Machine learning models can lose accuracy in production when the data they
      receive no longer resembles the data they were trained on. Many open-source
      tools aim to detect such drift, but they may use inconsistent terminology and
      implement different sets of methods. This paper proposes a multidimensional taxonomy of drift
      detection methods that distinguishes the detection target, defined explicitly
      as covariate drift ($P(X)$), prior drift ($P(y)$), or concept drift
      ($P(y \mid X)$); the information required at monitoring time; the algorithmic
      family; data compatibility; and execution characteristics. 
      We apply the taxonomy to seven open-source widely used tools: 
      River, Frouros, Alibi Detect, Evidently, NannyML, Deepchecks, and popmon, 
      mapping 105 detectors implementing 59 distinct methods, and analyse their
      interfaces, integration options, licensing, and maintenance. \\
      Moreover, methods with the same name can differ substantially in their 
      dimensionality, normalisation procedures, and decision rules. 
      A reported drift verdict should therefore be interpreted only 
      in conjunction with the monitored signal, the decision rule and configuration, and the specific tool version used.
     
      The results show that coverage is uneven rather than uniformly limited. Most
      detectors are label-agnostic, univariate batch tests of covariate drift.
      Furthermore, the number of implemented detectors is not necessarily indicative of 
      practical suitability, as reporting capabilities, integration options, licensing, 
      and maintenance activity vary substantially. 
      The taxonomy and the accompanying detector inventory give
      professionals a structured basis for selecting tools and support consistent
      terminology and reproducible evaluation of drift detection.
}

\keywords{Drift detection, Standardized framework, Taxonomy, Statistical tests, Machine learning operations}

\maketitle

\setcounter{tocdepth}{2}
\tableofcontents
\clearpage

\section{Introduction}
\label{sec:intro}

As machine learning (ML) systems are increasingly deployed in production, maintaining their performance over time has become a crucial challenge. In practice, the data encountered after deployment may differ from the data on which a model was trained, and the relationships between input variables and target outcomes may also change. These shifts, commonly described as distributional drift or concept drift, depending on the distribution affected, can compromise the reliability of machine learning operations (MLOps). If they remain undetected, they may reduce model accuracy and adversely affect downstream decisions and business or scientific outcomes.

Drift manifests in various forms - changes in input feature distributions
(covariate drift), alterations in the relationship between features and target
variables (concept drift), and shifts in label distributions (prior drift)
\citep{moreno2012unifying,Gama2014_survey}.

The ability to detect these changes promptly and accurately is essential for maintaining
ML system reliability and preventing performance degradation in production environments.

\subsection{Motivation}
\label{sec:motivation}

Modern ML systems operate in dynamic environments where data patterns continuously
evolve due to factors such as seasonal variations, changing user behavior, market
shifts, and unforeseen external events. Monitoring strategies that rely solely on
downstream performance metrics frequently surface drift only after it has already
degraded model accuracy, potentially compromising the reliability of model-based decisions 
and loss of user trust.

Our motivation is therefore two-fold. First, we aim to support professionals and
researchers who face a rapidly expanding ecosystem of drift-detection tools by
providing consistent terminology and a structured taxonomy for characterizing
their detection methods and capabilities. Second, we seek to systematically
analyse how existing tools differ in terms of supported drift types, algorithmic
method families, data compatibility, execution characteristics, and practical
implementation capabilities, thereby identifying coverage gaps and opportunities
for more consistent evaluation of drift detection systems.


\subsection{Research Gap and Contributions}
\label{sec:contribution}

Although a growing number of tools support drift detection, there is still
limited systematic understanding of how these tools differ in terms of the
methods they implement and the capabilities they provide in practice. Much of
the existing literature focuses either on the theoretical properties of
individual detection algorithms or on taxonomies at the algorithm level.
Comparatively, less attention has been paid to the software tools that make
these methods available to professionals. As a result, it remains difficult to
use consistent terminology, assess coverage across different types of drift, or
compare the practical characteristics of existing tools.

This study addresses several related \textbf{gaps}. First, \textbf{drift-related terminology is
not used consistently} across the literature or across software implementations.
For example, the terms ``data drift'' and ``covariate drift'' are sometimes
used interchangeably, even though they may refer to different types of
distributional change. Second, existing \textbf{taxonomies typically classify detection
methods according to their theoretical or algorithmic properties}. They do not
always bring together the detection target, label requirements, data
characteristics, execution mode, and computational properties in a single
framework. Third, there are few systematic comparisons of open-source drift
detection tools, particularly comparisons that connect the methods implemented
by a tool with its practical design and implementation characteristics.
Finally, \textbf{the coverage provided by existing tools} across drift types, data
settings, and execution requirements \textbf{has not been characterized consistently}.

Table~\ref{tab:gaps_contributions} summarizes these gaps and outlines how this
study addresses them.

\begin{table*}[h!]
      \centering
      \caption{Research Gaps and Corresponding Contributions}
      \label{tab:gaps_contributions}
      \scriptsize
      \renewcommand{\arraystretch}{1.1}
      \begin{tabular}{@{}p{4.5cm}p{6.5cm}@{}}
            \toprule
            \textbf{Research Gap} & \textbf{Our Contribution} \\
            \midrule
            Inconsistent terminology for different forms of drift
            (e.g., ``data drift'' and ``covariate drift'') &
            A unified terminology based on explicit definitions of covariate,
            prior, and concept drift in terms of $P(X)$, $P(y)$, and
            $P(y \mid X$ (Table~\ref{tab:notation}) \\
            \midrule
            Fragmented classifications of drift detection methods &
            A multidimensional taxonomy covering the detection target,
            detection requirements, algorithmic family, data compatibility,
            and execution and computational characteristics \\
            \midrule
            Limited connection between theoretical drift definitions and
            concrete detection methods &
            A systematic mapping of detection methods to drift types, label
            requirements, data characteristics, and execution settings \\
            \midrule
            Limited systematic analysis of open-source drift detection tools &
            A systematic analysis of River, Evidently, Alibi Detect, Frouros,
            NannyML, Deepchecks, and popmon covering both algorithmic coverage and practical
            tool-level characteristics \\
            \midrule
            Limited characterization of practical implementation capabilities &
            A comparative analysis of API design, documentation, integration,
            testing, maintenance, community support, and deployment
            characteristics \\
            \midrule
            Limited understanding of method coverage across tools and drift types &
            A tool--method mapping that identifies supported detection methods,
            method families, and their coverage within the unified taxonomy \\
            \bottomrule
      \end{tabular}
\end{table*}

Together, these contributions establish a unified basis for characterizing drift detection methods and the tools through which they are implemented. Beyond consolidating existing terminology and methodological approaches, the analysis provides a comparative assessment of tool capabilities across several dimensions, including drift-type coverage, supported data types, execution capabilities, and practical implementation features. The resulting multidimensional taxonomy and comparative tool-level assessment provide a structured foundation for future reproducible evaluations of drift detection tools under standardized experimental conditions.

\subsection{Paper Structure}
\label{sec:Paper-Structure}

This paper is organised as follows:

\begin{enumerate}
      \item \textbf{\nameref{sec:context-and-scope}} presents the scope of the study, distinguishing dedicated drift detection tools from broader monitoring
            platforms and clarifying which detection capabilities fall within the
            scope of our analysis.

      \item \textbf{\nameref{sec:related-work}} surveys prior research on concept drift detection, covering established definitions of drift, detection
            methodologies, existing taxonomies, and previous comparative studies.
            This section highlights the absence of systematic, tool-level analyses
            and standardized evaluation frameworks for drift detection capabilities.

      \item \textbf{\nameref{sec:method}} outlines the methodology employed in this
            study. We describe the selection of seven open-source drift detection
            tools, the development of a unified taxonomy, and the criteria used to
            characterize both detection methods and tool-level capabilities. The
            taxonomy organises methods along five dimensions: detection target,
            detection requirements, algorithmic family, data compatibility, and
            execution and computational characteristics. We also detail the procedure
            for mapping detection methods to their concrete implementations across
            the selected tools.

      \item \textbf{\nameref{sec:results}} reports the findings from our systematic
            analysis of the seven drift detection tools. We examine algorithmic
            coverage, alignment with the proposed taxonomy, data and execution
            capabilities, implementation and API (Application Programming Interface) characteristics, integration and
            deployment features, and key differences across tools.

      \item \textbf{\nameref{sec:discussion}} interprets the implications and
            limitations of our analysis. We discuss how the unified taxonomy supports
            consistent terminology and cross-tool comparison, reflect on limitations
            of both the evaluated tools and our analytical approach, and consider
            implications for reproducible evaluation of drift detection systems.

      \item \textbf{\nameref{sec:conclusion}} concludes the paper by summarising the
            main contributions and findings, and by outlining directions for future
            work toward standardised analysis and evaluation of drift detection
            methods and tools.
\end{enumerate}

\subsection{Context and Scope}
\label{sec:context-and-scope}

This study focuses on taxonomy applied to \emph{drift detection tools} as the unit of analysis, rather than on individual detection algorithms or broader machine learning monitoring platforms. The distinction is important because existing literature frequently discusses drift detection at different levels of abstraction, ranging from mathematical detection methods to complete MLOps monitoring systems. We therefore distinguish three categories of software solutions:

\begin{itemize}
\item \textbf{Detection libraries}: Software libraries that primarily provide standalone methods for identifying distributional changes or changes in predictive behaviour, such as Frouros~\citep{céspedessisniega2024frouros}.

  \item \textbf{Monitoring platforms}: Broader systems in which drift detection is one component of an integrated monitoring workflow, alongside capabilities such as data and model monitoring, visualization, reporting, or alerting.
  
  \item \textbf{Hybrid tools}: Solutions that combine a library-like collection of standalone drift detectors with higher-level monitoring, reporting, or operational capabilities, such as the open-source components of Evidently \citep{EvidentlyAI}.

\end{itemize}

Our analysis concentrates on the \emph{tool implementation layer}. We examine
which drift types, detection method families, data characteristics, and
execution modes are supported by each tool, and how these capabilities are
exposed through their software interfaces.

Accordingly, the \emph{tool}, rather than the individual detection algorithm,
is the primary unit of comparison. Detection algorithms
are examined as components of the tools in which they are implemented.
This perspective makes it possible to relate formal drift concepts and algorithmic
method families to their concrete software implementations and practical
characteristics, while maintaining a clear distinction between a detection
method and the software system that provides it.

The analysis is limited to open-source available tools that offer substantial
drift-detection functionality. It does not seek to compare complete MLOps
platforms or Software as a Service (SaaS) offers, introduce a new drift detection algorithm, or produce a universal
ranking of available tools. Instead, the aim is to develop an integrated,
multidimensional taxonomy and use it to systematically describe the detection
capabilities, method coverage, data and execution characteristics, and
implementation choices found across existing open-source drift detection tools.

The resulting classification taxonomy and detailed tool-level analysis provide a conceptual foundation
for future standardized and reproducible evaluations of drift detection tools.
Developing the corresponding evaluation infrastructure is beyond the scope of
this study and should be addressed separately in future work.


\section{Related Work}
\label{sec:related-work}

Research on drift detection spans several related, but distinct, lines of work:
the formal characterization of drift, taxonomies of detection methods, empirical
evaluation of detectors, and the development of practical software tools. This
section reviews these perspectives and positions the present study within this
literature.

\textbf{Drift Characterization and Method Taxonomies}

Early work established the conceptual foundations for reasoning about changing
data distributions. \citet{Tsymbal2004} provided one of the earliest systematic
discussions of concept drift, distinguishing between sudden and gradual changes
and discussing the distinction between changes in the data distribution and
changes that affect the predictive concept. This work remains influential because
it framed concept drift as a broader problem than simply detecting a change in
classification accuracy.

Subsequent work developed more comprehensive descriptions of drift. 
\citet{Gama2014_survey} surveyed concept-drift adaptation and organized the
literature around drift detection, adaptation strategies, evaluation procedures,
and applications. The survey also popularized the commonly used temporal
distinction between abrupt, gradual, incremental, and recurring drift. However,
its primary emphasis is on learning and adaptation methods rather than on a
formal multidimensional characterization of drift or the software systems that
implement such methods.

A more formal account was proposed by \citet{webb2017understanding}, who
characterized drift as change in a probability distribution over time and argued
that drift should be described rather than treated only as a binary event. Their
framework distinguishes properties including drift magnitude, duration, path
length, frequency, recurrence, and predictability. This perspective is
particularly relevant to evaluation because two scenarios may both contain drift
while differing substantially in how quickly, how strongly, and how often the
underlying distribution changes.

The distinction between different probability distributions has also been
developed in the dataset-shift literature. \citet{moreno2012unifying} provide a
unified mathematical treatment of dataset shift and distinguish changes in
$P(X)$, $P(y)$, and $P(y \mid X)$. These distinctions are important for
operational monitoring: a change in the feature distribution does not
necessarily imply a change in class prevalence or in the predictive relationship
between features and labels. In this study, we use this probabilistic
perspective to distinguish covariate drift, prior drift, and concept drift.

More recent reviews have extended these foundations through taxonomies of
detection methods. \citet{Bayram2022} review performance-aware drift detectors
and relate different forms of drift to changes in the relevant probability
distributions. Their work is especially useful for clarifying terminology and
for distinguishing data-distribution changes from changes that manifest through
predictive performance. \citet{Hinder2024} survey monitoring and unsupervised
drift detection, offering a taxonomy that distinguishes monitoring objectives,
detector designs, and explanation approaches. They also emphasise that
unsupervised detection typically identifies changes in observed data
distributions rather than changes in the conditional relationship
$P(y \mid X)$.

Several additional surveys organize the detector literature according to
algorithmic or operational properties. \citet{Lu_2018} structure learning under
concept drift around detection, understanding, and adaptation. 
\citet{AGRAHARI_2022} review concept-drift methods for data-stream mining and
group detectors according to their methodological principles. More recently,
\citet{chaudhari2024concept} classify detection techniques according to their
supervision requirements, whereas \citet{Arora_2024} review drift types,
detection and adaptation approaches, evaluation metrics, and open challenges.
\citet{Hovakimyan2024} identify statistical, window-based, and neural methods
as major families of concept-drift detection strategies.

Taken together, these studies provide substantial conceptual and algorithmic
coverage. Nevertheless, their taxonomies generally classify individual drift
phenomena, detection methods, or detector families. They do not systematically
map those methods to the practical capabilities and implementation
characteristics of the software tools through which professionals access them.

\textbf{Empirical Evaluation of Drift Detectors}

Empirical studies complement conceptual taxonomies by evaluating detector
behavior under controlled or real-world distributional changes.
\citet{datasetshift_detection} evaluate dataset-shift detection methods across
multiple datasets and controlled perturbations, demonstrating the usefulness of
two-sample tests and domain-classification approaches for detecting
distributional changes. \citet{Poenaru_2022} compare concept-drift detectors as
alarming systems under abrupt and gradual drift scenarios. Their analysis shows
that detection delay and false-alarm behavior are as important as whether a
detector eventually signals a change.

More recently, \citet{lukats2024benchmark} combine a systematic review of
fully unsupervised drift detectors with an empirical benchmark. They analyse ten
detectors conceptually, implement and evaluate seven of them on eleven
real-world data streams, and release their implementations and experimental
results. This work makes an important contribution to reproducible,
algorithm-level evaluation of unsupervised detectors. However, the unit of
comparison remains the individual algorithm rather than the software framework
that exposes and operationalises it.

Specialized reviews further demonstrate the breadth of drift-detection research.
For example, \citet{Garcia_2024} review concept-drift adaptation in text-stream
mining, covering drift types, detection and adaptation methods,
representations, simulation procedures, visualization, and real-world datasets.
Although these studies provide valuable empirical and domain-specific insights,
they focus on algorithms or detectors rather than on cross-tool implementation
differences.

\textbf{Statistical Detection Methods}

The algorithmic literature contains a broad range of statistical and
distribution-based methods\footnote{All methods references are provided in the Table~\ref{tab:detector-inventory}} that are now implemented in practical drift-detection
libraries. Classical sequential approaches include the Page-CUSUM procedure
\citep{Page1954} and geometrically weighted moving-average techniques
\citep{Geometric_det}. Other commonly used methods rely on distributional
comparisons, including Kolmogorov--Smirnov tests \citep{kolmogorov1951,dos2016fast},
Cramér--von Mises statistics \citep{cramer1928composition},
Anderson--Darling tests \citep{scholz1987k}, Mann--Whitney tests
\citep{Mann1947OnAT}, and divergence measures such as
Kullback--Leibler divergence \citep{kullback1951information},
Jensen--Shannon divergence \citep{lin1991divergence}, and
Bhattacharyya distance \citep{bhattacharyya1946measure}. Kernel-based
two-sample tests \citep{gretton2012kernel} and Wasserstein-type distances
\citep{Rubner2000} provide further options for multivariate or more general
distribution-comparison settings.

For supervised streaming settings, frequently studied methods include (Drift Detection Method) DDM
\citep{Gama2004Learning}, Early Drift Detection Method(EDDM) \citep{Baena2005EarlyDD}, Hoeffding Drift Detection Method (HDDM)
\citep{frias2015}, Reactive Drift Detection Method (RDDM) \citep{BARROS2017}, and ADaptive-WINdow approaches such
as ADWIN \citep{Bifet2007}. These methods differ in their label requirements,
monitored signal, assumptions about the data-generating process, sensitivity to
drift dynamics, and computational requirements. Consequently, the availability
of an algorithm in a library does not by itself determine whether it is suitable
for a particular monitoring setting. Its practical usefulness also depends on
how the method is implemented, configured, documented, and integrated into a
deployment workflow.

\textbf{Practical Tools and MLOps Context}

The increasing adoption of MLOps has shifted attention from isolated models and
algorithms towards the operational lifecycle of machine-learning systems.
\citet{kreuzberger2023machine} review MLOps concepts, architectures, and
lifecycle requirements, while \citet{Hewage2022}, \citet{Symeonidis2022}, and
\citet{Mboweni2022} identify monitoring and drift detection as important
capabilities in production ML systems. Broader platform comparisons, such as
\citet{Berberi2025}, consider drift detection as one feature among many MLOps
capabilities. They do not, however, provide a focused analysis of
drift-detection implementations or a controlled comparison of their behavior.

Existing work generally introduces these tools individually or evaluates the
algorithms that they contain. It rarely provides a systematic method-tool
mapping that identifies which detection methods are implemented by which
frameworks, which forms of drift they can address, what data and execution
settings they support, and how their practical software characteristics differ.

\textbf{This Study}

A persistent challenge across the literature is inconsistent terminology.
Terms such as dataset shift, data drift, covariate drift, concept drift, and
model drift are often used with overlapping meanings. Building on formal
distinctions in the dataset-shift literature \citep{moreno2012unifying} and
recent drift-characterization work \citep{webb2017understanding,Bayram2022,Hinder2024},
we use explicit probabilistic notation throughout this study. In particular, we
distinguish changes in $P(X)$, $P(y)$, and $P(y \mid X)$ and refer to these as
covariate drift, prior drift, and concept drift, respectively.

In Table~\ref{tab:related-work-comparison}, drift characterization denotes an
explicit conceptual or formal account of drift types and temporal dynamics,
whereas method taxonomy refers to a structured classification of detection
approaches. Empirical evaluation indicates whether a study experimentally
assesses detector behavior; ``partial'' denotes an analysis or evaluation that
does not constitute a general reproducible benchmark. The remaining columns
identify the study's unit of analysis: drift, algorithms, detectors 
(how a specific drift method/algorithm is implemented in a particular tool), or
tools and indicate whether it includes a tool-level analysis and a systematic
mapping between detection methods and their software implementations.

\begin{table}[t]
\centering
\footnotesize
\renewcommand{\arraystretch}{1.50}
\setlength{\tabcolsep}{2.5pt}

\caption{Comparison of representative drift-characterization, taxonomy, and evaluation studies with our work}
\label{tab:related-work-comparison}

\begin{tabularx}{\textwidth}{
  @{}
  >{\raggedright\arraybackslash}p{2.00cm}
  >{\centering\arraybackslash}p{2.15cm}
  *{5}{>{\centering\arraybackslash}X}
  @{}
}
\toprule
\textbf{Work} &
\shortstack{\textbf{Drift}\\\textbf{characterization}} &
\shortstack{\textbf{Method}\\\textbf{taxonomy}} &
\shortstack{\textbf{Empirical}\\\textbf{evaluation}} &
\shortstack{\textbf{Unit of}\\\textbf{analysis}} &
\shortstack{\textbf{Tool-level}\\\textbf{analysis}} &
\shortstack{\textbf{Method-tool}\\\textbf{mapping}} \\
\midrule

\citet{Tsymbal2004}
& \checkmark & -- & -- & Drift & -- & -- \\

\citet{Gama2014_survey}
& \checkmark & \checkmark & -- & Algorithms & -- & -- \\

\citet{webb2017understanding}
& \checkmark & -- & -- & Drift & -- & -- \\

\citet{Bayram2022}
& \checkmark & \checkmark & -- & Detectors & -- & -- \\

\citet{Hinder2024}
& \checkmark & \checkmark & Partial & Detectors & -- & -- \\

\citet{Garcia_2024}
& \checkmark & \checkmark & \checkmark & Algorithms & -- & -- \\

\citet{lukats2024benchmark}
& \checkmark & \checkmark & \checkmark & Algorithms & -- & -- \\

\citet{Poenaru_2022}
& \checkmark & \checkmark & \checkmark & Detectors & -- & -- \\

\textbf{Our work}
& \checkmark & \checkmark & -- & Tools & \checkmark & \checkmark \\

\bottomrule
\end{tabularx}
\end{table}

This study is therefore complementary to existing taxonomies and benchmarks.
Prior work has primarily examined questions such as ``What types of drift can
occur?'', ``Which detection methods are available?'', or ``How well does a
detector perform under a particular evaluation scenario?'' Our study instead
addresses the practitioner-oriented question: ``Which software tools provide which drift-detection capabilities, 
and how do their implementations and operational characteristics compare?'' 
We answer this question through a unified taxonomy, a systematic mapping between methods and tools, and a documented tool-level analysis.

\section{Methodology}
\label{sec:method}

\subsection{Tool Selection and Scope}
\label{subsec:tool-selection}

\begin{itemize}
    \item \textbf{Candidate identification}: Candidate tools were collected in October 2026 from four sources: (i)~GitHub and GitLab\footnote{\url{https://gitlab.com}} repositories tagged \texttt{drift-detection}, \texttt{concept-drift}, \texttt{data-drift}, \texttt{covariate-drift}, \texttt{covariate-shift}, or \texttt{prior-drift}; (ii)~the Python Package Index, which indexes packages independently of their hosting platform; (iii)~tools covered in prior MLOps platform comparisons~\citep{Berberi2025}; and (iv)~tools referenced in the related work (Section~\ref{sec:related-work}). On GitHub, the topics \texttt{drift-detection}, \texttt{concept-drift}, \texttt{data-drift}, and \texttt{covariate-shift} returned 1213, 175, 235, and 36 public repositories, respectively, while \texttt{covariate-drift} returned none. GitLab returned a single project, under \texttt{drift-detection}: a self-hosted monitoring platform outside the scope defined in Section~\ref{sec:context-and-scope}. For each topic, we screened the 20 most-starred repositories. We discarded repositories unrelated to ML drift (e.g., infrastructure-as-code or configuration drift), datasets, paper-specific code, tutorials, and curated lists, which left 19~candidate tools.

\textbf{Inclusion criteria}: A candidate was included if it met all of the following criteria:
\begin{itemize}[itemsep=0.25em]
      \item[(a)] \textbf{Publicly available source code} under an open-source or source-available licence, so that detector implementations can be inspected directly. Licence restrictions on production use are reported separately (Section~\ref{subsec:integration-deployment-results}).
      \item[(b)] \textbf{Python implementation:} detectors are exposed through a Python (remains the dominant language for machine learning and data science development~\citep{octoverse2025}.) API and implemented within the package itself, rather than delegated to an external runtime such as the Java Virtual Machine.
      \item[(c)] \textbf{Breadth of drift detection:} at least five distinct drift detection methods implemented and directly invocable through the package's Python interface.
      \item[(d)] \textbf{Development history:} at least one release within the three years preceding candidate identification.
      \item[(e)] \textbf{Adoption:} a peer-reviewed software publication or at least 200~GitHub stars.\\
\end{itemize}
\par
\textbf{Selected tools}: Seven candidates met all criteria, while the remaining twelve were excluded because they failed at least one 
criterion, as reported in Table~\ref{tab:excluded-tools}.

\begin{table}[!htbp]
  \centering
  \caption{Candidate tools not included in the analysis}
  \label{tab:excluded-tools}
  \footnotesize
  \setlength{\tabcolsep}{4pt}
  \begin{tabularx}{\textwidth}{@{}l>{\raggedright\arraybackslash}Xll@{}}

    \toprule
    Tool & Reason & Repository & Criterion \\
    \midrule
    MOA              & Java library; no Python API                     & \href{https://github.com/Waikato/moa}{\texttt{Waikato/moa}} & (b) \\
    CapyMOA          & Python wrapper; detectors run in MOA (JVM)      & \href{https://github.com/adaptive-machine-learning/CapyMOA}{\texttt{adaptive-machine-learning/CapyMOA}} & (b) \\
    Eurybia          & Single method (domain classifier)               & \href{https://github.com/MAIF/eurybia}{\texttt{MAIF/eurybia}} & (c) \\
    TFDV             & Data validation; few drift comparators          & \href{https://github.com/tensorflow/data-validation}{\texttt{tensorflow/data-validation}} & (c) \\
    whylogs          & Data profiling; few drift tests                 & \href{https://github.com/whylabs/whylogs}{\texttt{whylabs/whylogs}} & (c) \\
    scikit-multiflow & Last release Jun 2020; superseded by River      & \href{https://github.com/scikit-multiflow/scikit-multiflow}{\texttt{scikit-multiflow/scikit-multiflow}} & (d) \\
    TorchDrift       & Last release Mar 2021                           & \href{https://github.com/TorchDrift/TorchDrift}{\texttt{TorchDrift/TorchDrift}} & (d) \\
    Menelaus         & Last release Dec 2022                           & \href{https://github.com/mitre/menelaus}{\texttt{mitre/menelaus}} & (d) \\
    CinnaMon         & No activity since Dec 2022                      & \href{https://github.com/zelros/cinnamon}{\texttt{zelros/cinnamon}} & (d) \\
    Tornado          & No PyPI release; no activity since Oct 2023     & \href{https://github.com/alipsgh/tornado}{\texttt{alipsgh/tornado}} & (d) \\
    Autonomous Loop  & Monitoring platform; no adoption evidence       & \href{https://gitlab.com/Roxanne_Ardary/autonomous-loop}{\texttt{Roxanne\_Ardary/autonomous-loop}}\textsuperscript{\dag} & scope, (e) \\
    DriftImpact      & No adoption evidence (0 stars, no publication)  & \href{https://github.com/serkanars/driftimpact}{\texttt{serkanars/driftimpact}} & (e) \\
    \bottomrule
  \end{tabularx}
  \par\smallskip
  {\scriptsize \textsuperscript{\dag}Hosted on GitLab; all other repositories are hosted on GitHub.}
\end{table}

All seven, River \citep{river}, Frouros \citep{céspedessisniega2024frouros}, Alibi Detect \citep{alibi-detect}, Evidently \citep{EvidentlyAI}, NannyML \citep{nannyml}, Deepchecks \citep{deepchecks}, and popmon \citep{popmon}, form the basis of this analysis; together they cover streaming and batch execution, detection libraries and hybrid monitoring tools (Section~\ref{sec:context-and-scope}), and statistical, sequential, and model-based detection. 
Table~\ref{tab:excluded-tools} lists the candidates that were excluded and the reason.

\end{itemize}

\subsection{Taxonomy Construction}
\label{subsec:taxonomy-construction}

The taxonomy was constructed by consolidating complementary dimensions
identified in prior drift-detection definitions, taxonomies, surveys, and
empirical studies. Rather than treating existing classifications as mutually
exclusive, we extracted dimensions that characterize different aspects of
drift detection and organized them into a multidimensional representation.
The resulting taxonomy is defined at the detection-method level. It distinguishes
\emph{what} a method detects, \emph{what information must be available at monitoring time}, \emph{how}
the detection is performed, \emph{what data} it can process, and \emph{how}
it executes them. These dimensions are subsequently used to characterize detection methods
and map them to their implementations in the selected tools.

\begin{table}[!hbp]
      \centering
      \caption{Mathematical Notation}
      \label{tab:notation}
      \begin{tabular}{@{}lp{8cm}@{}}
            \toprule
            \textbf{Symbol}             & \textbf{Definition}                                           \\
            \midrule
            $\mathcal{X}$               & Input feature space                                           \\
            $\mathcal{Y}$               & Target variable space                                         \\
            $X$                         & Input feature vector (random variable)                        \\
            $y$                         & Target variable (random variable)                             \\
            $P(X)$                      & Marginal probability distribution of features                 \\
            $P(y)$                      & Marginal probability distribution of target                   \\
            $P(y \mid X)$               & Conditional probability distribution of target given features \\
            $P_{\text{ref}}(\cdot)$     & Reference (training) probability distribution                 \\
            $P_{\text{test}}(\cdot)$    & Test (production) probability distribution                    \\
            $\mathcal{D}_{t}$           & Data observed at time $t$                                     \\
            $\mathcal{W}_{\text{ref}}$  & Reference window (baseline period)                            \\
            $\mathcal{W}_{\text{curr}}$ & Current window (monitoring period)                            \\
            $\tau$                      & Detection threshold                                           \\
            $\alpha$                    & Significance level for statistical tests                      \\
            \bottomrule
      \end{tabular}
\end{table}

To ensure clarity and consistency throughout this work, Table~\ref{tab:notation}
presents the mathematical notation used throughout this paper.

\subsection{Unified Drift Detection Taxonomy}
\label{subsec:unified-taxonomy}

This section presents the resulting multidimensional taxonomy for
characterizing drift detection methods.

\begin{figure}[htpb]
    \centering
    \includegraphics[width=1.0\textwidth]{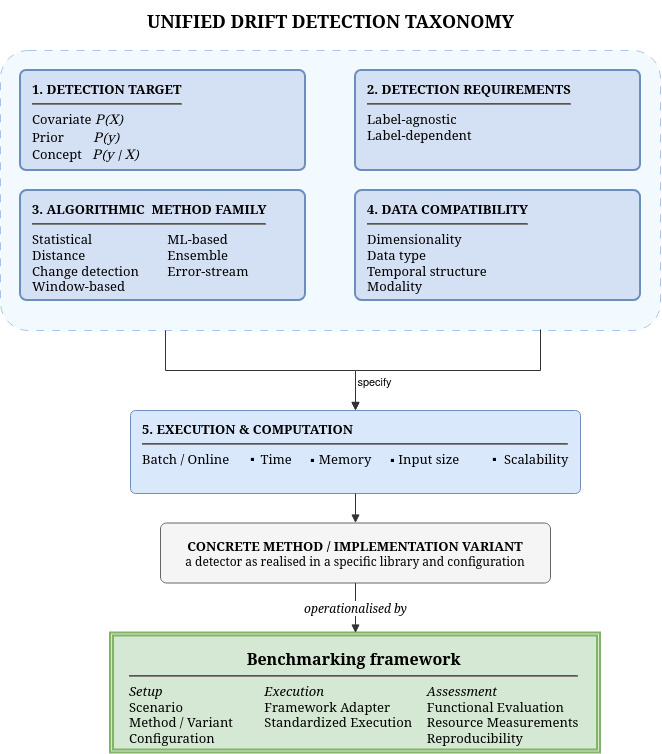}
    \caption{Multidimensional taxonomy of drift detection methods}
    \label{fig:taxonomy}
\end{figure}

The taxonomy distinguishes the
detection target, detection requirements, algorithmic method family, data
compatibility, and execution and computational characteristics.

Figure~\ref{fig:taxonomy} summarises these dimensions and their relationship
to concrete detection methods and implementations.

The taxonomy comprises five complementary dimensions:

\begin{enumerate}
    \item \textbf{Detection Target:} the distributional component or predictive
    relationship being monitored;
    \item \textbf{Detection Requirements:} whether labeled outcomes are required;
    \item \textbf{Algorithmic Method Family:} the methodological principle used
    for detecting change;
    \item \textbf{Data Compatibility:} the characteristics of the data that can be processed; and
    \item \textbf{Execution and Computational Characteristics:} how the method
    operates and the computational constraints associated with its execution.
\end{enumerate}

These dimensions are complementary rather than hierarchical: a detection
method is characterized by a combination of properties across dimensions.
Jointly, these dimensions specify a concrete implementation variant of a detector, 
which is operationalized through benchmarking under standardized scenarios and 
configurations to assess its functional behaviour, resource usage and reproducibility.


\paragraph{Running Example}
\label{par:running-example}

To make the notation in Table~\ref{tab:notation} concrete, we use a hypothetical
credit-risk system throughout the taxonomy. A bank deploys a classifier that
predicts whether a customer will repay a personal loan, where $X$ denotes
customer and loan characteristics and $y$ the repayment outcome. Thus,
$P(X)$ describes the distribution of loan applicants, $P(y)$ the distribution
of repayment outcomes, and $P(y \mid X)$ the relationship between applicant
characteristics and repayment. 

Table~\ref{tab:excerpt-credit-risk} shows illustrative records from a synthetically generated credit-risk dataset, split into the 2024 reference window and the 2026 current window using the four input features and the observed loan outcome.

\begin{table}[htbp]
      \centering
      \caption{Illustrative records from the synthetically generated credit-risk dataset}
      \label{tab:excerpt-credit-risk}
      \footnotesize
      \textbf{Credit risk} --- boundary 2026-01-01; reference
      $\mathcal{W}_{\mathrm{ref}}$: 2024 applications, current
      $\mathcal{W}_{\mathrm{curr}}$: 2026 applications\\[3pt]
      \begin{tabular}{@{}llrrrrl@{}}
            \toprule
            \tableheader{Split}
            & \tableheader{\texttt{application\_id}}
            & \tableheader{\texttt{income}}
            & \tableheader{\texttt{age}}
            & \tableheader{\texttt{credit\_score}}
            & \tableheader{\texttt{loan\_amount}}
            & \tableheader{\texttt{outcome}} \\
            &
            & (\euro)
            & (years)
            & 
            & (\euro)
            & \\
            \midrule
            Reference & A001 & 82{,}000 & 43 & 760 & 12{,}000 & Repay \\
            Reference & A002 & 55{,}000 & 29 & 680 & 15{,}000 & Repay \\
            Reference & A003 & 38{,}000 & 52 & 620 & 10{,}000 & Default \\
            \addlinespace
            Current   & A007 & 46{,}000 & 24 & 670 & 13{,}000 & Repay \\
            Current   & A008 & 51{,}000 & 27 & 690 & 16{,}000 & Default \\
            Current   & A009 & 78{,}000 & 39 & 720 & 17{,}000 & Default \\
            \bottomrule
      \end{tabular}
\end{table}

\textbf{Setup:} The model is trained on historical applications with feature vector
$X = (\textit{Income}, \textit{Age}, \textit{CreditScore}, \textit{LoanAmount}) \in \mathcal{X}$
and target $y \in \mathcal{Y} = \{\textsf{Repay}, \textsf{Default}\}$, and it estimates the
conditional distribution $P(y \mid X)$: \emph{given a customer's characteristics, how likely
are they to repay?} A single application is one observation
$x = (\text{€}82{,}000,\, 43,\, 760,\, \text{€}12{,}000)$ with label $y = \textsf{Repay}$. The reference
window $\mathcal{W}_{\text{ref}}$ contains the applications of 2024 (the training period) and
induces $P_{\text{ref}}$; the current window $\mathcal{W}_{\text{curr}}$ contains the
applications of 2026 (the deployed period) and induces $P_{\text{test}}$.
Table~\ref{tab:running-example} instantiates each symbol of Table~\ref{tab:notation} in these
terms.

\begin{figure}[htbp]
    \centering
    \includegraphics[width=0.85\textwidth]{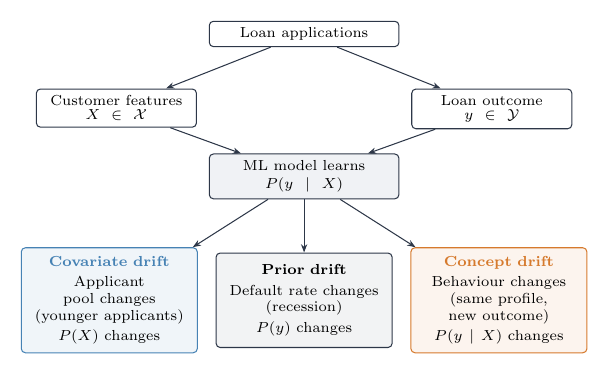}
    \caption{Schematic of the credit-risk running example.}
    \label{fig:drift-schematic}
\end{figure}

\begin{figure}[htbp]
    \centering

    \begin{subfigure}[b]{0.80\textwidth}
        \centering
        \includegraphics[width=\linewidth]{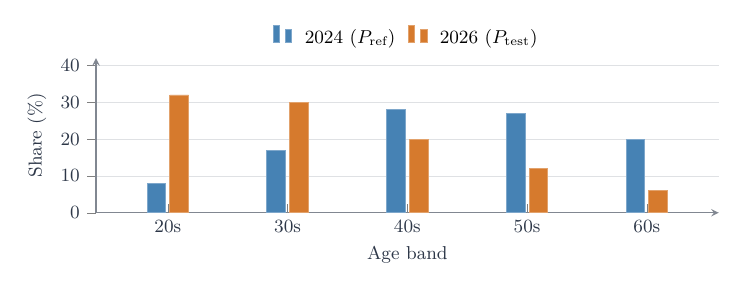}
        \caption{Covariate: $P(X)$ shifts young.}
        \label{fig:drift-cov}
    \end{subfigure}
    \vspace{2mm}
    
    \begin{subfigure}[b]{0.80\textwidth}
        \centering
        \includegraphics[width=\linewidth]{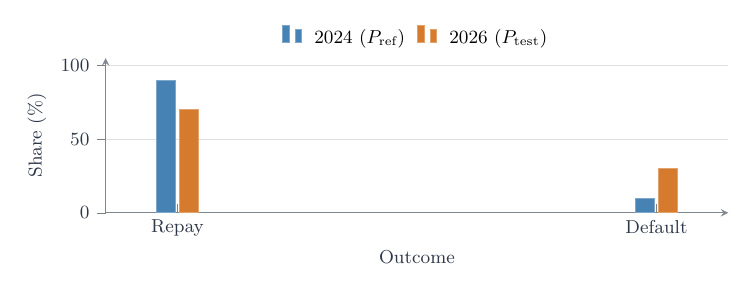}
        \caption{Prior: $P(y)$ default rate rises.}
        \label{fig:drift-prior}
    \end{subfigure}

    \vspace{2mm}

    \begin{subfigure}[b]{0.80\textwidth}
        \centering
        \includegraphics[width=\linewidth]{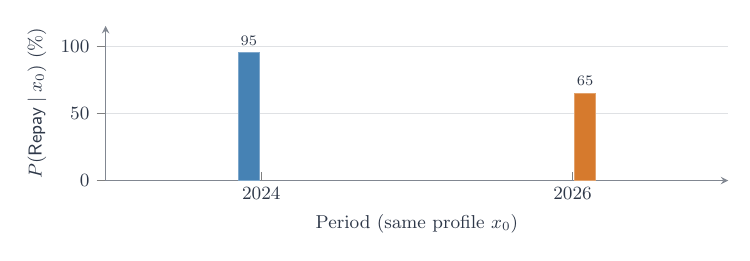}
        \caption{Concept: $P(y \mid x_0)$ drops.}
        \label{fig:drift-concept}
    \end{subfigure}

    \caption{The quantified view of the three drift types of the running example.}
    \label{fig:drift-types}
\end{figure}

Drift is any discrepancy between $P_{\text{ref}}$ and $P_{\text{test}}$, and its
\emph{type} is determined by \emph{which} of the distributions $P(X)$, $P(y)$,
or $P(y \mid X)$ changes. The three canonical types each correspond to a
different business story, summarised schematically in
Figure~\ref{fig:drift-schematic} and quantified in Figure~\ref{fig:drift-types}.

\begin{table}[h!]
      \centering
      \caption{Instantiation of the mathematical notation used in this manuscript, and in particular in the credit-risk running example.}
      \label{tab:running-example}
      \small
      \begin{tabular}{@{}llp{5.5cm}@{}}
            \toprule
            \textbf{Symbol}             & \textbf{Meaning}       & \textbf{Value in the running example}                    \\
            \midrule
            $\mathcal{X}$               & Input feature space    & Customer profiles: income, age, credit score, loan amount \\
            $\mathcal{Y}$               & Target variable space  & $\{\textsf{Repay}, \textsf{Default}\}$                    \\
            $X$                         & Input feature vector   & One customer profile                                      \\
            $y$                         & Target variable        & Loan outcome                                              \\
            $x$                         & One observation        & $(\text{€}82{,}000,\, 43,\, 760,\, \text{€}12{,}000)$,
            labelled $\textsf{Repay}$                                                                                       \\
            $P(X)$                      & Marginal of features   & Composition of the applicant pool (e.g.\ age mix)         \\
            $P(y)$                      & Marginal of target     & Overall default rate                                      \\
            $P(y \mid X)$               & Conditional of target  & Repayment probability of a \emph{given} profile;
            what the model learns                                                                                           \\
            $P_{\text{ref}}(\cdot)$     & Reference distribution & Applications of 2024 (training)                           \\
            $P_{\text{test}}(\cdot)$    & Test distribution      & Applications of 2026 (deployed)                           \\
            $\mathcal{W}_{\text{ref}}$  & Reference window       & Loan applications submitted in 2024                       \\
            $\mathcal{W}_{\text{curr}}$ & Current window         & Loan applications submitted in 2026                       \\
            \bottomrule
      \end{tabular}
\end{table}

\textbf{Covariate drift ($P(X)$ changes):} The bank launches a mobile app aimed at young
customers, so the applicant pool skews younger (Figure~\ref{fig:drift-cov}). Crucially, a
customer with a given income and credit score is \emph{still} equally likely to repay: only
the \emph{input population} moves, while the input--output relationship is untouched.
Formally,
\[
      P_{\text{ref}}(X) \neq P_{\text{test}}(X),
      \qquad
      P_{\text{ref}}(y \mid X) = P_{\text{test}}(y \mid X).
\]

\textbf{Prior drift ($P(y)$ changes):} A recession begins and the overall default rate rises
from 10\% to 30\% (Figure~\ref{fig:drift-prior}). Customers with identical characteristics
behave exactly as before; there are simply more high-risk customers in the pool. Only the
\emph{label marginal} shifts:
\[
      P_{\text{ref}}(y) \neq P_{\text{test}}(y),
      \qquad
      P_{\text{ref}}(X \mid y) = P_{\text{test}}(X \mid y).
\]

\textbf{Concept drift ($P(y \mid X)$ changes):} This is the central case. Interest rates rise
sharply, so a customer earning \euro80{,}000 with a credit score of 720---who two years ago
repaid 95\% of the time---now repays only 65\% of the time, because the monthly repayments
have become unaffordable (Figure~\ref{fig:drift-concept}). The customer profile is unchanged;
their \emph{behaviour} changed. The \emph{same} $x$ now maps to a different distribution over
$\mathcal{Y}$:
\[
      P_{\text{ref}}(y \mid X) \neq P_{\text{test}}(y \mid X).
\]
Concept drift can directly invalidate the learned input–output relationship and therefore may require model adaptation or retraining. This asymmetry motivates the
distinction between label-dependent and label-free detection methods discussed in
Section~\ref{subsubsec:detection-requirements}.

Figure~\ref{fig:drift-types} quantifies the three drift types in the running
example. Under covariate drift (Figure~\ref{fig:drift-types}a), the age
marginal $P(X)$ moves toward younger applicants, while the relationship
$P(y \mid X)$ remains unchanged. Under prior drift
(Figure~\ref{fig:drift-types}b), the label marginal $P(y)$ shifts as the
default rate rises from 10\% to 30\%. Under concept drift
(Figure~\ref{fig:drift-types}c), the repayment probability for the fixed
profile $x_0 = (\text{€}80{,}000,\ \text{credit score } 720)$ falls from
95\% to 65\%: the input is identical, but its output distribution has changed.

\subsubsection{Detection Target}
\label{subsubsec:detection-target}


We first classify detection methods according to the distributional quantity
they are designed to monitor. Following \citet{moreno2012unifying} and
\citet{Bayram2022}, we distinguish three detection targets: covariate drift
($P(X)$), prior drift ($P(y)$), and concept drift ($P(y \mid X)$).

\begin{itemize}
      \item \textbf{Concept drift detection methods} – Techniques that identify changes in the
            relationship between features and labels, formally defined as a change in the
            conditional distribution $P_{\text{ref}}(y \mid X) \neq P_{\text{test}}(y \mid X)$.
            This represents changes in the underlying relationship between inputs and outputs,
            affecting model decision boundaries. Detection generally requires access to labeled outcomes or an observable 
            proxy for predictive error.\\
            In the credit-risk example, interest rates rise and the same customer profile changes from a 95\% to a 65\% repayment probability.

      \item \textbf{Covariate drift detection methods} – Techniques that detect changes in the input
            feature distribution, formally defined as a change in the marginal distribution
            $P_{\text{ref}}(X) \neq P_{\text{test}}(X)$. This represents shifts in the input
            space that may affect model performance if the model is sensitive to the feature
            distribution. These methods can operate on unlabeled data and are particularly
            useful in production environments where labels are unavailable or delayed.\\
            In the credit-risk example, the bank's mobile app attracts younger customers, shifting the applicant pool while $P(y \mid X)$ remains unchanged.

      \item \textbf{Prior drift detection methods} – Techniques that identify shifts in the marginal
            distribution of labels, formally defined as a change in the target distribution
            $P_{\text{ref}}(y) \neq P_{\text{test}}(y)$. Such changes represent shifts in class prevalence or the distribution
            of target outcomes.\\
            In the credit-risk example,
        a recession increases the default rate from 10\% to 30\%.
\end{itemize}

We adopt the term ``covariate drift'' rather than the
ambiguous ``data drift'' to specifically refer to changes in $P(X)$. This addresses
confusion in the literature \citep{DatadriftMonitoring_whylabs, datacamp_drift,Hanqing_review2019} where ``data drift'' has been used to refer to various types of distributional changes.

\subsubsection{Detection Requirements}
\label{subsubsec:detection-requirements}

The detection target (Section~\ref{subsubsec:detection-target}) specifies
\emph{what} a method is intended to monitor. Detection requirements specify
\emph{what information must be available at monitoring time} for the method to
operate. These dimensions are related but distinct: methods aimed at the same
target may require different inputs. In production settings, such requirements
are often decisive because ground-truth labels may arrive late, be available
only for a subset of observations, or be unavailable altogether.

\paragraph{Supervision in the literature}

Existing reviews commonly classify drift-detection methods according to their
degree of supervision. For example, \citet{chaudhari2024concept} distinguish
three classes:

\begin{itemize}
\item \textbf{Supervised methods} use ground-truth labels to monitor
predictive performance, prediction errors, or changes in the
relationship between features and targets.
\item \textbf{Semi-supervised methods} combine labelled and unlabelled
observations and are intended for settings in which labels are
available only for part of the data or arrive with a delay.
\item \textbf{Unsupervised methods} operate without ground-truth labels
and monitor changes in input data or other observable quantities.
\end{itemize}

This classification describes how methods use labelled data, but does not fully
characterize the information they require during deployment. In particular, the
semi-supervised category may contain methods with substantially different
behaviour depending on whether labels are available immediately, intermittently,
or only after a delay.

\paragraph{Label requirement}

For the present taxonomy, we use an operational distinction based on whether a
detection statistic consumes observed outcomes for the monitored data:

\begin{itemize}
\item \textbf{Label-dependent methods} require observed outcomes $y$.
They include methods that compare label distributions and methods
that monitor prediction errors or other performance signals.
\item \textbf{Label-agnostic methods} do not require observed outcomes.
They monitor input features, predictions, scores, or other
quantities available before the true outcome is known.
\end{itemize}

Under this definition, a semi-supervised method is label-dependent whenever its
detection statistic uses labels. Its effective detection latency is therefore
bounded below by the time required to obtain those labels. This makes explicit
an operational constraint that is not captured by the
supervised/semi-supervised/unsupervised classification alone.

\paragraph{Model-output requirement}

A second operational requirement is whether a detector can operate directly on
observed data or requires outputs from the deployed predictive model:

\begin{itemize}
\item \textbf{Model-independent methods} operate on observed features or
labels and do not require access to the deployed model or its
outputs.
\item \textbf{Model-output-dependent methods} require predictions,
probability scores, confidence values, residuals, or per-instance
errors produced by the deployed model.
\end{itemize}

This distinction concerns access to model-derived outputs rather than white-box
access to model parameters or internals. The label and model-output requirements
are independent. For example, an error-stream detector such as DDM
\citep{Gama2004Learning} requires both labels and predictions, because it
monitors the discrepancy between a prediction and its observed outcome.
Prediction-distribution monitoring requires model outputs but no labels, whereas
two-sample tests on input features require neither.

\paragraph{Label-agnostic methods}
Without observed labels, neither $P(y)$ nor $P(y \mid X)$ can be estimated
directly from the feature stream. Label-agnostic methods may nevertheless use
model outputs to infer these quantities indirectly, but such approaches rely
on assumptions that exclude some forms of drift.
\begin{enumerate}
      \item \textbf{Prior drift without labels.} Label-shift estimators infer
            changes in $P(y)$ from the outputs of a fixed classifier. This
            inference assumes that the distribution of features within each
            class remains unchanged \citep{lipton2018}. If the
            features associated with a class also change, a change in the
            model's outputs cannot be attributed solely to a change in
            $P(y)$.

      \item \textbf{Concept drift without labels.} Label-free performance
            estimation may indicate that covariate drift is likely to affect
            predictive performance, but it cannot establish that the
            relationship $P(y \mid X)$ has changed. Prediction-distribution
            monitoring has the same limitation: for a fixed model and stable
            $P(X)$, the distribution of model predictions remains unchanged
            even if $P(y \mid X)$ changes.

      \item \textbf{Covariate drift as an early warning.} A change in $P(X)$
            indicates that the input distribution has changed, but does not
            imply a change in $P(y \mid X)$ or a decline in predictive
            performance \citep{moreno2012unifying}.
\end{enumerate}

\subsubsection{Algorithmic Method Family}
\label{subsubsec}

Building on the drift types defined above, we next classify detection methods
according to their underlying algorithmic approach. This dimension describes
\emph{how} a method constructs evidence for drift and is therefore
complementary to the drift type and execution mode. The families are
literature-oriented and are not intended to form a mutually exclusive
classification. In practice, a detector may combine several of the mechanisms
described below.

\begin{itemize}
    \item \textbf{Statistical Test-Based Methods}
These methods formulate drift detection as a statistical hypothesis test and
assess whether observed data are consistent with a reference distribution or
process. Examples include the Kolmogorov--Smirnov, Anderson--Darling,
Cramér--von Mises, chi-square, Fisher exact, Mann--Whitney $U$, and related
tests. Such tests can be applied to feature distributions, model outputs, or
performance statistics, and therefore do not correspond to a single drift
type.

\item \textbf{Distance- and Divergence-Based Methods}
These methods quantify differences between reference and current data using
a distance, divergence, or discrepancy measure. Examples include Maximum
Mean Discrepancy, Wasserstein distance, Jensen--Shannon divergence,
Kullback--Leibler divergence, Hellinger distance, Energy distance, and Total
Variation distance. Drift is typically indicated when the measured
difference exceeds a predefined or statistically determined threshold.

\item \textbf{Sequential Change-Detection Methods}
These methods process observations sequentially and accumulate evidence for a
change in a monitored statistic or process. Examples include CUSUM,
Page--Hinkley, and Bayesian online changepoint detection. Their defining
characteristic is the sequential accumulation and evaluation of evidence,
rather than the particular statistic being monitored. Sequential methods may
therefore also incorporate statistical tests or adaptive windows.

\item \textbf{Window-Based Methods}
Window-based methods maintain or compare subsets of observations from
different points in the data stream. Drift is detected when the statistics
of a recent window differ sufficiently from those of a reference or
historical window. Windowing is particularly common in streaming detection,
where the choice and adaptation of the reference period affects sensitivity
to abrupt and gradual changes. Adaptive Windowing (ADWIN) is a representative
example. Because windowing specifies how observations are selected rather
than how their differences are quantified, it can be combined with
statistical tests, distance measures, or sequential procedures.

\item \textbf{Performance- and Error-Based Methods}
These methods monitor the predictive performance of a deployed model rather
than the input distribution directly. A common approach is to construct a
stream of prediction errors and detect changes in its error rate or another
performance statistic. DDM, EDDM, HDDM, and RDDM are representative examples.
Such methods require outcome information during monitoring and provide a
direct signal of changes in predictive performance. They are therefore
particularly relevant to supervised concept-drift detection. However, a
change in predictive performance does not uniquely identify concept drift,
as covariate or prior drift may also affect the error rate.

\item \textbf{Model-Based Methods}
Model-based methods use a learned model or representation as part of the
detection procedure. For example, a classifier can be trained to distinguish
reference observations from current observations; successful discrimination
then provides evidence that the two distributions differ
\citep{datasetshift_detection}. Other approaches learn representations of
reference data and detect deviations using reconstruction errors or
model-derived scores, as in autoencoder-based detection. The defining
characteristic is that a learned model contributes directly to the
construction of the drift signal.

\item \textbf{Ensemble and Composite Methods}
Some methods combine multiple detectors, statistics, or predictive models
rather than relying on a single detection mechanism. Ensemble methods may
combine detectors with different sensitivities or detection principles,
while composite methods combine several statistics or processing steps
within a single detection procedure. These approaches are therefore better
understood as compositional strategies that can incorporate other algorithmic
families rather than as mutually exclusive alternatives to them.

\end{itemize}

The families above should consequently be interpreted as complementary
algorithmic perspectives rather than a strict partition of the literature.
For example, a method may use a sliding or adaptive window to construct
reference and current samples, apply a statistical test or distance measure
to those samples, and subsequently use a sequential decision rule to
determine whether drift has occurred. Similarly, a performance-based
detector may employ a statistical test internally. This overlap reflects the
fact that drift detection methods are often composed of several algorithmic
components.

The algorithmic method family therefore represents one dimension of the
overall drift-detection taxonomy. It is complementary to the classification
by drift type, detection requirements, and execution mode. The taxonomy
focuses on the major algorithmic strategies established in the literature
while allowing individual methods to exhibit characteristics of more than
one family.

\subsubsection{Data Compatibility}
\label{subsubsec:data-compatibility}


Methods differ in the types and structures of data they can process. Unlike the
previous dimensions, which describe what a method detects and how detection is
performed, this dimension describes the characteristics of the input data that
a method can accept. A mismatch may make a method inapplicable rather than merely reduce its detection performance. 
The characteristics below are illustrated using the hypothetical credit-risk system introduced in
Section~\ref{par:running-example}. The corresponding data are synthetic and serve only to clarify the taxonomy.

\textbf{Data analysis scope} Methods may analyse individual features
independently or model several features jointly.

\begin{itemize}
    \item \textbf{Univariate}: Methods analyse each feature independently,
    typically producing a separate drift statistic or verdict for each
    feature. In the credit-risk example, a univariate method could
    analyse \texttt{Income}, \texttt{Age}, \texttt{CreditScore}, and
    \texttt{LoanAmount} separately.

  \item \textbf{Multivariate}: Methods analyse multiple features jointly,
        allowing them to capture dependencies and interactions between
        variables. In the credit-risk example, a multivariate method could
        analyse the joint distribution of \texttt{Income}, \texttt{Age},
        \texttt{CreditScore}, and \texttt{LoanAmount}.

\end{itemize}

The distinction is important because changes in the joint distribution may
not be apparent from individual feature distributions. Conversely, methods
designed only for univariate inputs may require features to be monitored
separately and may not capture changes in dependencies between them.

\textbf{Data Types} The type of each input attribute determines which
statistical operations, tests, or distance measures can be applied.

\begin{itemize}
    \item \textbf{Continuous}: Methods operate on real-valued measurements,
    using distributional tests or distances such as the
    Kolmogorov--Smirnov test, Cramér--von Mises test, Anderson--Darling
    test, or Wasserstein distance. In the credit-risk example,
    \texttt{Income}, \texttt{Age}, \texttt{CreditScore}, and
    \texttt{LoanAmount} can be represented as continuous attributes.

  \item \textbf{Categorical}: Methods operate on discrete categories,
        typically using category frequencies or probability distributions.
        Examples include chi-square tests, proportion tests, total
        variation, and Jensen--Shannon divergence. A credit-risk system
        could, for example, contain categorical attributes such as
        \texttt{EmploymentType} or \texttt{LoanPurpose}.
  
  \item \textbf{Mixed}: Methods or frameworks support datasets containing
        both continuous and categorical attributes, either through a
        unified multivariate procedure or by applying type-appropriate
        procedures to individual attributes.

\end{itemize}

\textbf{Temporal Structure:} A usable time index determines how reference and current
windows are formed and whether streaming methods apply.
For drift detection, temporal structure is particularly important because the reference 
and current distributions are typically intended to represent different points or periods 
in the evolution of the deployed system. 
When observations have a meaningful temporal order, windows can be defined chronologically, 
allowing a detector to compare historical behaviour with more recent observations. 
In the absence of such an order, reference and current samples must
instead be constructed using another partitioning mechanism.

\begin{itemize}
      \item \textbf{Time-indexed}: Observations have an associated time or
meaningful temporal order. This structure supports methods that
compare successive periods or process observations sequentially.

    \item \textbf{Cross-sectional}: Observations do not have a meaningful temporal order 
    for the detection task. Reference and current samples must therefore be defined using another criterion, 
    such as separate populations or sampling periods that are not interpreted as a continuous temporal stream.
\end{itemize}

\textbf{Modality.} Drift detection methods may also differ in the data
modalities they support. Common modalities include tabular data, time series,
text, images, and other structured or unstructured inputs. Some methods
operate directly on the original representation, whereas others require a
transformation into numerical features or learned representations before
drift can be assessed. The present taxonomy uses tabular synthetic data in
the running example to illustrate the data-compatibility dimension; support
for other modalities is considered separately where relevant.

Overall, data compatibility describes the structural requirements imposed by
a detection method, including the dimensionality, data types, temporal
structure, and modality of its inputs. These characteristics determine
whether a method can be applied directly, requires preprocessing or
transformation, or is fundamentally incompatible with the available data.

\subsubsection{Execution and Computational Characteristics}
\label{subsubsec:execution-computation}

This dimension describes \emph{how a detector is executed and what computational
constraints it imposes}, independently of its underlying detection mechanism.
These characteristics determine how a method can be deployed and at what data
scale it remains practical.

\begin{itemize}
\item \textbf{Execution model}: Whether observations are processed
incrementally, in mini-batches, or in full batches.
\item \textbf{Memory complexity}: The memory required as the number of
observations or features increases, ranging from constant-space
summaries to methods requiring storage of pairwise relationships.
\item \textbf{Time complexity}: How computational cost grows with input
size, dimensionality, or other relevant parameters.
\item \textbf{Input size constraints}: Whether the method or its
implementation requires subsampling, truncation, or other
restrictions on the amount of data processed at once.
\item \textbf{Scalability}: The ability to maintain practical execution
as data volume or dimensionality increases.
\end{itemize}

Input size constraints are particularly important because subsampling or
truncation can affect the statistical result itself, not only the runtime.
Thus, computational limitations may influence both the feasibility and the
interpretation of a detector's output.

These characteristics complement the preceding classification by algorithmic
method family and are distinct from the software framework or MLOps platform
through which a detector is integrated.

\subsection{Tool-Level Analysis Criteria}
\label{subsec:tool-level-analysis}

Each tool is characterized along five criteria. The first applies the unified
taxonomy (Section~\ref{subsec:unified-taxonomy}) to the methods implemented by
the tool; the remaining four capture implementation and operational properties
that affect their practical use. All criteria were assessed using the tool's
source code, official documentation, and public repository at the versions
listed in Table~\ref{tab:tool-overview}:

\begin{itemize}
\item \textbf{Algorithmic Coverage}

For each detection method exposed by a tool, we record its detection target,
label and model-output requirements, algorithmic family, supported data
characteristics, and execution mode. Method names are normalised to a common
terminology so that equivalent methods can be matched across tools. Coverage
is reported as the set of taxonomy cells represented by each tool, showing
which combinations of detection targets, requirements, and execution
characteristics are supported.

\item \textbf{API and Implementation Characteristics}

We examine how detectors are exposed, including expected input formats,
reference and test-data interfaces, configuration of thresholds and
significance levels, returned outputs such as verdicts, statistics, or
$p$-values, and support for incremental updates. We also record
implementation constraints that affect applicability, such as categorical-data
handling and input-size limitations.

\item \textbf{Documentation and Usability}

We assess the completeness of API references, availability of tutorials and
working examples, documentation of methods (including theoretical assumptions and default parameters),
and availability of reports or visualizations that support the interpretation of
detection results.

\item \textbf{Integration and Deployment}

Drift detection is typically operated within a broader MLOps workflow
\citep{Berberi2025}. Taking this into account, we distinguish three integration patterns:
\emph{embedded}, where an MLOps platform provides the detector as a native
component; \emph{pipeline-step}, where the detector is invoked as a step or
component of an orchestrated pipeline; and \emph{custom}, where detection code
is executed in user-defined workflows and its results are logged to a tracking
or monitoring platform. For each tool, we record documented integrations and
support for batch and streaming deployment.

\item \textbf{Testing, Maintenance, and Community}

We consider indicators of long-term sustainability, including automated tests
and continuous integration, release activity, the organisation responsible
for maintenance, community activity, and licensing. We distinguish
OSI-approved open-source licenses from source-available licenses with
production-use restrictions and note functionality reserved for commercial
editions.

\end{itemize}

\subsection{Tool-Method Mapping Procedure}
\label{subsec:tool-method-mapping}

The mapping links each detection method in the taxonomy to its concrete
implementations in the selected tools. We distinguish three levels: a
\emph{method} is the underlying statistical or algorithmic procedure (e.g.,
the Kolmogorov--Smirnov test); a \emph{variant} is a distinct execution form
of that method, such as batch or streaming; and a \emph{detector} is the
class or function through which a tool exposes a variant. The mapping is
constructed at the detector level and then normalised and aggregated to
methods and variants.

\begin{itemize}
    \item \textbf{Method Coverage Across Tools}: Detectors were enumerated from each tool's public API at the analysed version
and cross-checked against its documentation. A detector is counted as
supported only if it is available in the open-source release; capabilities
restricted to commercial or cloud editions are recorded separately. Detector
names are normalised to common method terminology so that equivalent methods
can be matched across tools. Distinct execution variants of the same method
are retained separately when they differ in execution mode or computational
characteristics. Each detector is then assigned a value for each applicable
taxonomy dimension defined in Section~\ref{subsec:unified-taxonomy}.

    \item \textbf{Tool-Specific Implementations}: Tools expose detectors in different ways, which determines how the mapping is
constructed. Where tools maintain registries specifying available methods and
supported feature types, these registries are used as the primary source for
data compatibility. Where detectors are exposed as classes or functions,
their interfaces and documentation are used to determine requirements and
compatibility. Detectors that require externally supplied components, such as
a trained classifier or kernel, are included in the mapping and flagged
accordingly because their operation depends partly on the supplied component.

\item \textbf{Supervised Concept-Drift Method Alignment}: The detection target of a method is assigned according to the signal it
monitors, rather than according to how a tool labels the method. Error-stream
detectors such as DDM, EDDM, HDDM, and RDDM monitor prediction errors and are
therefore classified as label-dependent detectors of predictive performance.
At the detector level, their direct input is the error stream; at the
monitoring-pipeline level, constructing that stream requires both predictions
and observed labels.

Sequential change detectors such as ADWIN, Page--Hinkley, and KSWIN can
operate on different univariate signals. Their detection target is therefore
determined by the signal supplied to them. They are classified as
concept-drift detectors when applied to a prediction-error stream, but as
covariate-drift detectors when applied directly to feature streams.
Conversely, distribution-based detectors that compare feature distributions
monitor $P(X)$ and are classified as covariate-drift detectors regardless of
whether they operate online or in batches. This rule prevents execution mode
from being confused with detection target.

\end{itemize}

\clearpage

\section{Results: Systematic Analysis of Drift Detection Tools}
\label{sec:results}

This section applies the unified taxonomy (Section~\ref{subsec:unified-taxonomy}) and the tool-level criteria (Section~\ref{subsec:tool-level-analysis}) to the seven selected tools. We treat each publicly exposed detector: a class, function, or registered test that implements a drift-detection method in the open-source release, as the unit of analysis. All findings refer to the default branch of each tool’s public repository as of beginning of October 2026 and to the release versions listed in Table~\ref{tab:tool-overview}. Capabilities available only in commercial editions are reported separately and are not included in the counts. The complete detector-level inventory is provided in Table~\ref{tab:detector-inventory} (Appendix~\ref{app:detector-inventory}); all counts in this section are derived from that inventory.

Following the methodology, we do not aggregate the criteria into a single coverage score. The criteria are heterogeneous, and any weighting would be arbitrary. Instead, the matrices below report the evidence for each criterion, and the accompanying text draws qualitative conclusions from the patterns they reveal.

\subsection{Overview of the Analysed Tools}
\label{subsec:tool-overview}

Table~\ref{tab:tool-overview} provides a high-level overview of the seven tools: River \citep{river}, Frouros \citep{céspedessisniega2024frouros}, Alibi Detect \citep{alibi-detect}, Evidently \citep{EvidentlyAI}, and NannyML \citep{nannyml}. They correspond to the three archetypes introduced in Section~\ref{sec:context-and-scope}. 

\begin{table}[htbp]
      \centering
      \caption{Overview of the analysed tools. Versions are the latest releases at the
      time of analysis; the detector count follows the inventory in
      Table~\ref{tab:detector-inventory}.}
      \label{tab:tool-overview}
      \footnotesize
      \renewcommand{\arraystretch}{1.2}
      \setlength{\tabcolsep}{3.5pt}
      \begin{tabularx}{\textwidth}{@{}l>{\raggedright\arraybackslash}Xc>{\raggedright\arraybackslash}p{2.0cm}>{\raggedright\arraybackslash}p{1.50cm}c@{}}
            \toprule
            \tableheader{Tool} & \tableheader{Primary purpose} & \tableheader{Version}
            & \tableheader{Data scope} & \tableheader{Mode} & \tableheader{\# of Detectors} \\
            \midrule
            River            & Online machine learning; drift detection is one module & 0.26.1
                                           & Univariate numeric or binary streams & Streaming & 8 \\
            Frouros & Drift detection in ML systems & 0.9.0
                                           & Tabular, mainly numerical & Batch and streaming & 32 \\
            Alibi Detect & Drift, outlier and adversarial detection & 0.13.0
                                           & Tabular, image, text, time series, graphs & Batch and online & 17 \\
            Evidently  & Evaluation and monitoring of ML and LLM systems & 0.7.23
                                           & Tabular, text, embeddings & Batch & 25 \\
            NannyML        & Post-deployment monitoring and performance estimation & 0.13.1
                                           & Tabular & Batch (chunked) & 8 \\
            Deepchecks     & Testing and validation of ML models and data; drift checks are one category & 0.19.1
                                           & Tabular, text, images & Batch & 8 \\
            popmon         & Monitoring the stability of datasets over time & 1.4.12
                                           & Tabular & Batch (time slots) & 7 \\
            \bottomrule
      \end{tabularx}
\end{table}

Frouros and Alibi Detect are \emph{detection libraries}: drift detection is their primary purpose, and they expose detectors as stand-alone objects. River is an online machine-learning library in which drift detection is one module among many, intended to be embedded in incremental learners. Evidently, NannyML, Deepchecks, and popmon are \emph{hybrid tools}: their detectors are integrated into a monitoring or validation workflow that adds reporting and visualisation. NannyML adds performance estimation; Deepchecks groups its drift checks with other model and data checks into suites evaluated against pass/fail conditions. Whereas popmon builds stability reports over successive time slots with traffic-light alerts.\\
The detector counts in Table~\ref{tab:tool-overview} measure breadth only. Instead, the coverage of the taxonomy is assessed in the following subsections dimension by dimension.

\subsection{Algorithmic Coverage}
\label{subsec:algorithmic-coverage-results}

Table~\ref{tab:taxonomy-heatmap} maps the seven tools onto the taxonomy.

The upper panel records the level of support for each detection target: \ding{108}~denotes dedicated and documented interface for the target (which may reuse generic tests), \ding{109}~denotes support achievable by applying a generic detector to the relevant signal (label, prediction, or error column), and --~denotes that the target is not available in the open-source release. 

The lower panels report the number of detectors from each tool that fall into each category of the detection-requirement, algorithmic-family, data-compatibility, and execution dimensions. Shading increases with the number of detectors (1--2, 3--5, 6--10, ${>}10$). Because algorithmic families are not mutually exclusive, a detector may be counted in multiple family rows.
Table~\ref{tab:detector-inventory} lists the underlying detectors.

\begin{sidewaystable}
\centering
\caption{Taxonomy $\times$ tool coverage map showing detection-target support and the distribution of detectors across taxonomy categories}
\label{tab:taxonomy-heatmap}
\footnotesize
\renewcommand{\arraystretch}{1.15}
\setlength{\tabcolsep}{4pt}
\begin{tabularx}{\textwidth}{@{}l*{7}{>{\centering\arraybackslash}X}@{}}
\toprule
\tableheader{Taxonomy category} & \tableheader{River} & \tableheader{Frouros} & \tableheader{Alibi Detect} & \tableheader{Evidently} & \tableheader{NannyML} & \tableheader{Deepchecks} & \tableheader{popmon} \\
\midrule
\multicolumn{8}{@{}l}{\textit{Detection target (support level)}} \\
\quad Covariate $P(X)$ & \cellcolor{heat!15}\ding{109} & \cellcolor{heat!45}\ding{108} & \cellcolor{heat!45}\ding{108} & \cellcolor{heat!45}\ding{108} & \cellcolor{heat!45}\ding{108} & \cellcolor{heat!45}\ding{108} & \cellcolor{heat!45}\ding{108} \\
\quad Prior $P(y)$ & -- & \cellcolor{heat!15}\ding{109} & \cellcolor{heat!15}\ding{109} & \cellcolor{heat!45}\ding{108} & \cellcolor{heat!15}\ding{109} & \cellcolor{heat!45}\ding{108} & \cellcolor{heat!15}\ding{109} \\
\quad Concept $P(y\mid X)$ (error stream) & \cellcolor{heat!45}\ding{108} & \cellcolor{heat!45}\ding{108} & \cellcolor{heat!15}\ding{109} & -- & -- & \cellcolor{heat!15}\ding{109} & -- \\
\quad Model output $P(\hat{y})$ / scores & -- & \cellcolor{heat!15}\ding{109} & \cellcolor{heat!45}\ding{108} & \cellcolor{heat!45}\ding{108} & \cellcolor{heat!45}\ding{108} & \cellcolor{heat!45}\ding{108} & \cellcolor{heat!15}\ding{109} \\
\quad Label-free performance estimation & -- & -- & -- & -- & \cellcolor{heat!45}\ding{108} & -- & -- \\
\midrule
\multicolumn{8}{@{}l}{\textit{Detection requirements (number of detectors)}} \\
\quad Label-agnostic, model-independent & -- & \cellcolor{heat!55}19 & \cellcolor{heat!55}13 & \cellcolor{heat!55}25 & \cellcolor{heat!38}8 & \cellcolor{heat!38}7 & \cellcolor{heat!38}7 \\
\quad Signal-dependent (any univariate stream) & \cellcolor{heat!24}3 & \cellcolor{heat!38}6 & \cellcolor{heat!12}2 & -- & -- & -- & -- \\
\quad Label- and prediction-dependent (error stream) & \cellcolor{heat!24}5 & \cellcolor{heat!38}7 & -- & -- & -- & -- & -- \\
\quad Label-dependent, model-independent & -- & -- & -- & -- & -- & \cellcolor{heat!12}1 & -- \\
\quad Model-output-dependent, label-agnostic & -- & -- & \cellcolor{heat!12}2 & -- & -- & -- & -- \\
\midrule
\multicolumn{8}{@{}l}{\textit{Algorithmic method family$^{\dagger}$ (number of detectors)}} \\
\quad Statistical test & \cellcolor{heat!12}1 & \cellcolor{heat!55}11 & \cellcolor{heat!38}9 & \cellcolor{heat!55}11 & \cellcolor{heat!12}2 & \cellcolor{heat!12}2 & \cellcolor{heat!24}3 \\
\quad Distance / divergence & -- & \cellcolor{heat!38}10 & \cellcolor{heat!38}7 & \cellcolor{heat!38}10 & \cellcolor{heat!24}4 & \cellcolor{heat!24}3 & \cellcolor{heat!24}4 \\
\quad Sequential change detection & \cellcolor{heat!12}2 & \cellcolor{heat!24}5 & -- & -- & -- & -- & -- \\
\quad Window-based & \cellcolor{heat!24}3 & \cellcolor{heat!24}4 & \cellcolor{heat!24}4 & -- & -- & -- & -- \\
\quad Performance / error-based & \cellcolor{heat!24}5 & \cellcolor{heat!38}7 & -- & -- & -- & -- & -- \\
\quad Model-based & -- & -- & \cellcolor{heat!24}5 & \cellcolor{heat!24}3 & \cellcolor{heat!12}2 & \cellcolor{heat!24}4 & -- \\
\quad Composite / ensemble & -- & -- & \cellcolor{heat!12}1 & \cellcolor{heat!12}2 & -- & -- & -- \\
\midrule
\multicolumn{8}{@{}l}{\textit{Data compatibility (number of detectors)}} \\
\quad Univariate & \cellcolor{heat!38}8 & \cellcolor{heat!55}29 & \cellcolor{heat!38}9 & \cellcolor{heat!55}18 & \cellcolor{heat!38}6 & \cellcolor{heat!24}5 & \cellcolor{heat!38}6 \\
\quad Multivariate & -- & \cellcolor{heat!24}3 & \cellcolor{heat!38}8 & \cellcolor{heat!38}7 & \cellcolor{heat!12}2 & \cellcolor{heat!24}3 & \cellcolor{heat!12}1 \\
\quad Continuous features & \cellcolor{heat!24}3 & \cellcolor{heat!55}24 & \cellcolor{heat!55}14 & \cellcolor{heat!55}14 & \cellcolor{heat!38}6 & \cellcolor{heat!24}5 & \cellcolor{heat!38}7 \\
\quad Categorical / binary features & -- & \cellcolor{heat!12}1 & \cellcolor{heat!24}4 & \cellcolor{heat!38}10 & \cellcolor{heat!38}6 & \cellcolor{heat!24}4 & \cellcolor{heat!38}6 \\
\quad Non-tabular (text, image, embeddings) & -- & -- & \cellcolor{heat!55}13 & \cellcolor{heat!38}6 & -- & \cellcolor{heat!38}7 & -- \\
\midrule
\multicolumn{8}{@{}l}{\textit{Execution (number of detectors)}} \\
\quad Batch (reference vs.\ current sample) & -- & \cellcolor{heat!55}17 & \cellcolor{heat!55}13 & \cellcolor{heat!55}25 & \cellcolor{heat!38}8 & \cellcolor{heat!38}8 & \cellcolor{heat!38}7 \\
\quad Streaming (per-observation update) & \cellcolor{heat!38}8 & \cellcolor{heat!55}15 & \cellcolor{heat!24}4 & -- & -- & -- & -- \\
\midrule
\textbf{Detectors in open-source release} & \textbf{8} & \textbf{32} & \textbf{17} & \textbf{25} & \textbf{8} & \textbf{8} & \textbf{7} \\
\bottomrule
\end{tabularx}
\end{sidewaystable}

Some insights as follows:
\begin{itemize}
    \item \textbf{Breadth and overlap}: Across the seven tools, the inventory contains 105 detectors that implement 59 distinct methods after name normalisation. Overlap between tools is limited. Of the 59 methods, 36 are implemented by a single tool, 14 by two tools, four by three tools, three by four tools, one by five tools, and one by six tools. The \textit{Kolmogorov--Smirnov} test is the most widely shared method: six tools implement it as a two-sample drift detector. The \textit{Chi-square} test is available in five. River implements both only as running statistics, not as two-sample drift detectors. \textit{Frouros} offers the largest set (32 detectors), followed by \textit{Evidently} (25) and \textit{Alibi Detect} (17). River, \textit{NannyML}, and \textit{Deepchecks} each expose eight, and \textit{popmon} seven. Each tool contributes methods that no other tool provides: twelve for Frouros and Evidently, seven for Alibi Detect, two each for Deepchecks and popmon, and one each for NannyML (PCA reconstruction error) and River (FHDDM).

    \item \textbf{Detection target}: Covariate drift is the common denominator. Every tool, except River, provides
dedicated, label-agnostic detectors for $P(X)$, and these account for 79 of the 105
detectors. Supervised concept-drift detection is available only in River and
Frouros, through detectors that consume a 0/1 prediction-error stream (DDM, EDDM,
HDDM, RDDM, ECDD, STEPD, and FHDDM) or a user-supplied univariate signal (ADWIN,
KSWIN, Page--Hinkley, CUSUM, BOCD). Alibi Detect supports this setting only
partially: its documentation recommends the Fisher exact test detectors for
monitoring instance-level model errors, but no other detector targets
$P(y \mid X)$. Neither Evidently, NannyML, nor popmon  provides a concept-drift detector.
NannyML's documentation states this explicitly and lists the absence of concept
drift as an assumption of its label-free performance estimators \citep{viquez2023_nannyml}.
No tool implements a method designed specifically for $P(y)$. Evidently and Deepchecks are the only tools with a dedicated interface for the target column. Evidently's drift preset accepts separate tests for numerical and categorical targets, and Deepchecks provides a label drift check. In both cases these are the same two-sample tests applied to features. In the other tools, prior drift can be monitored only by applying a test to the label column, which Frouros documents explicitly \citep{frouros_concepts}; popmon profiles the label like any other column.

Drift in model outputs is supported natively by Alibi Detect, through the
classifier- and regressor-uncertainty detectors and black-box shift-detection
preprocessing, by Evidently through the prediction column, by NannyML, whose
univariate calculator accepts \texttt{y\_pred} and \texttt{y\_pred\_proba} and 
by Deepchecks through its prediction drift check, which compares predicted classes 
or class probabilities. popmon can monitor a prediction column only as an ordinary feature. Label-free performance estimation is unique to NannyML.

\item \textbf{Algorithmic families}: The families separate mainly by execution model. Sequential and error-based detectors occur only in River and Frouros, and window-based detectors only in tools with streaming support (River, Frouros, Alibi Detect), whereas model-based detectors are available only in batch mode. Alibi Detect provides five model-based detectors, Deepchecks four, Evidently three, and NannyML two. Popmon is limited to statistical tests and distance measures applied to binned data. It computes \textit{pulls} to quantify deviations from reference values in units of the reference standard deviation. Configurable traffic-light thresholds classify these deviations as green, yellow, or red, helping identify potential data drift or anomalies.
Statistical tests and distance measures dominate the remaining batch coverage, while composite detectors are rare. Alibi Detect covers five of seven families; Frouros also covers five but has no model-based detector.
The clearest examples are Evidently's dataset-level drift decision, which aggregates column-level drift results based on their share, and Alibi Detect's mixed-type tabular detector, which combines K-S and chi-square tests across numerical and categorical features \cite{evidently_data_drift, alibi_tabular_drift}.

\item \textbf{Terminological and implementation divergence}: Shared method names can obscure substantial differences across implementations. River and Frouros classify ADWIN~\citep{Bifet2007}, KSWIN~\citep{RAAB2020_kswin}, Page--Hinkley~\citep{Page1954}, CUSUM~\citep{Page1954}, and BOCD~\citep{adams2007bayesian} as \emph{concept drift} detectors, although these methods are applicable to any univariate signal. Consequently, their effective detection target is determined by the signal supplied by the user (Section~\ref{subsec:tool-method-mapping}), rather than by the module under which they are categorised. By contrast, Frouros, Evidently, and NannyML use \emph{data drift} to refer to changes in $P(X)$, while Alibi Detect employs \emph{drift} as a more generic term.
Deepchecks names its checks after the compared column (\emph{feature}, \emph{label}, and \emph{prediction drift}), and popmon speaks of dataset \emph{stability} rather than drift.

Moreover, methods bearing the same name may rely on different statistics or decision rules:
\begin{itemize}
      \item Evidently applies its empirical MMD statistic to individual features, whereas the MMD-based detectors in Alibi Detect and Frouros operate on the joint feature vector, consistent with the multivariate formulation of the kernel two-sample test~\citep{gretton2012kernel}.
      \item Evidently normalises its Wasserstein distance by the standard deviation of the reference distribution, whereas Frouros's EMD~\citep{Rubner2000} and NannyML's Wasserstein implementation do not apply this normalisation. Deepchecks instead rescales both samples to the unit interval and trims the outer 2.5\% quantiles before computing the distance.
      \item Alibi Detect aggregates per-feature Kolmogorov--Smirnov $p$-values~\citep{kolmogorov1951} while controlling for multiple testing
      \citep{alibidetect_integrations}. In contrast, Evidently and Frouros return a separate verdict for each feature, while NannyML derives its alert threshold from the variability of the statistic across reference chunks rather than from a $p$-value.
      \item Deepchecks reports only the Kolmogorov--Smirnov statistic and compares it with a fixed cut-off (default 0.2), whereas popmon applies the test to binned histograms and converts the statistic into a $p$-value and a $z$-score.
        \item PSI is implemented by four tools, but Deepchecks applies it to categorical columns only and floors bin proportions at 1\%, whereas popmon adds a small constant to every bin.

\end{itemize}
A shared method name therefore does not imply comparable verdicts across tools.

\end{itemize}
\subsection{Data and Execution Capabilities}
 \label{subsec:data-execution-capabilities}

Table~\ref{tab:data-execution} summarises how the tools ingest data, form
reference and current samples, calibrate thresholds, and scale.

\begin{sidewaystable}
      \centering
      \caption{Data and execution capability matrix.}
      \label{tab:data-execution}
      \tiny
      \renewcommand{\arraystretch}{1.1}
      \begin{tabularx}{\textwidth}{@{}>{\raggedright\arraybackslash}p{1.9cm}*{7}{>{\raggedright\arraybackslash}X}@{}}
            \toprule
            & \tableheader{River} & \tableheader{Frouros} & \tableheader{Alibi Detect} & \tableheader{Evidently} & \tableheader{NannyML} & \tableheader{Deepchecks} & \tableheader{popmon} \\
            \midrule
            Execution model
            & Per-observation streaming only
            & Batch (17 detectors) and per-observation streaming (15)
            & Batch (13) and per-instance online (4)
            & Batch: one reference vs.\ one current dataset per report
            & Chunked batch: per-chunk comparison with a reference period
            & Batch: train vs.\ test dataset per check or suite
            & Batch per time slot vs.\ a reference; incremental via histogram stitching \\
            \midrule
            Reference data
            & None; detectors self-calibrate on the stream
            & \texttt{fit} on a reference sample (data drift); none (concept drift)
            & Reference sample; optional update (last-$n$ or reservoir sampling)
            & Reference dataset per report
            & Reference period, split into chunks
            & Train dataset, passed with each test dataset
            & Self, external, rolling, expanding, or previous slot \\
            \midrule
            Decision threshold
            & Method parameters (e.g.\ confidence $\delta$, $\alpha$)
            & $p$-value or distance; permutation test via callback
            & $p$-value with Bonferroni/FDR correction; online: expected run time (ERT)
            & Per-test default ($p$-value or distance), overridable per column
            & Standard deviation of the reference chunks, or constant
            & Optional conditions on the drift score (default 0.2; labels 0.15; domain classifier 0.25)
            & Traffic lights on pulls and $z$-scores ($\pm4\sigma$, $\pm7\sigma$) \\
            \midrule
            Input format
            & Python scalars, one per \texttt{update} call
            & NumPy arrays; scalars for streaming
            & NumPy arrays, tensors, or lists (with preprocessing)
            & pandas DataFrame with column schema
            & pandas DataFrame with timestamp and column roles
            & pandas DataFrame in a dataset wrapper (tabular, text, vision)
            & pandas or Spark DataFrame with a time axis; or histograms \\
            \midrule
            Feature types
            & Numeric or binary signal
            & Numerical; categorical via chi-square only
            & Numerical; categorical via chi-square and mixed-type detector
            & Numerical, categorical, text, embeddings; test chosen automatically
            & Continuous and categorical
            & Numerical (KS, EMD), categorical (Cram\'er's V, PSI); text and image properties
            & Numerical and categorical via histograms \\
            \midrule
            Dimensionality
            & Univariate signal
            & Mainly univariate (29); multivariate MMD and Bhattacharyya
            & Univariate with correction, or multivariate kernel and classifier detectors
            & Per-column; multivariate for embeddings and dataset share
            & Per-column; multivariate reconstruction and classifier
            & Per-column; multivariate domain classifiers
            & Per-column; 2D histograms for feature pairs \\
            \midrule
            Modalities
            & Tabular streams
            & Tabular
            & Tabular, image, text, time series, graphs (via preprocessing)
            & Tabular, text, embeddings
            & Tabular
            & Tabular, text, images
            & Tabular \\
            \midrule
            Labels / model outputs
            & Error-stream detectors need both
            & Concept detectors need both
            & Optional (error monitoring, uncertainty)
            & Optional (target and prediction columns)
            & Optional; performance estimation without labels
            & Optional; label- and prediction-drift checks; PPS change needs labels
            & Optional; treated as ordinary columns \\
            \midrule
            Scalability support
            & Constant-memory updates; Rust-backed ADWIN
            & NumPy; no accelerated backend
            & GPU backends (TensorFlow, PyTorch, KeOps)
            & Spark engine for four tests
            & Chunking; LightGBM classifier
            & Subsampling (100{,}000 rows; 10{,}000 for the domain classifier)
            & Histogram summaries; Spark backend \\
            \bottomrule
      \end{tabularx}
\end{sidewaystable}

Some insights as follows:

\begin{itemize}
    \item \textbf{Execution model}:
The tools follow three execution patterns. River supports fully continuous processing, updating each detector with single observations and requiring no reference sample, though multivariate inputs must first be reduced to a univariate signal. Frouros combines both modes: its concept-drift detectors and two data-drift detectors operate per observation, while its remaining data-drift detectors operate in batch. Alibi Detect is largely mini-batch based, although four detectors also accept single instances. Evidently, NannyML, Deepchecks, and popmon are batch-oriented. Evidently compares a reference and a current dataset per report, and Deepchecks compares a train and a test dataset per check. NannyML compares reference data with chunks of the analysis period, and popmon compares each time slot with a self, external, rolling, or expanding reference. popmon can also extend a report by stitching the histograms of new batches, which brings it closest to streaming among the batch tools.

    \item \textbf{Data compatibility}: Univariate analysis dominates: 81 of the 105 detectors analyse one feature or signal at a time. Multivariate detectors are concentrated in Alibi Detect (8), Evidently's embedding and dataset-level detectors (7), and Deepchecks's domain classifiers (3). Frouros, NannyML, and popmon contribute only three, two, and one respectively.

The tools differ most in their handling of categorical data. Frouros supports categorical features only
through the chi-square test, whereas Evidently (10 detectors), NannyML (6), popmon (6), and Deepchecks (4) handle mixed tabular data natively. Evidently selects a test automatically from the column type and sample size, and Deepchecks from the column type. Non-tabular data is supported by Alibi Detect (13 detectors), Deepchecks (7), through text and image properties and embeddings, and Evidently (6).

    \item \textbf{Computational characteristics}:
    Kernel-based and permutation-based detectors scale quadratically with sample size. Among the tools considered, only Alibi Detect offers dedicated support for this setting through GPU backends and KeOps~\citep{charlier2021}. Evidently provides a Spark engine for four of its tests, popmon can build its histograms with Spark, and River implements ADWIN in Rust. Nevertheless, several implementations impose practical resource constraints that may limit their applicability to large-scale or long-running monitoring scenarios:
    \begin{itemize}
          \item Alibi Detect's MMD and LSDD detectors may require sample-size limits to remain within available memory.
          \item Alibi Detect's online kernel detectors perform a forward pass for each instance, which can become computationally expensive for long streams.
          \item Frouros's Bayesian online change detector maintains the full run-length matrix, resulting in memory consumption that grows quadratically with stream length.
          \item Deepchecks subsamples both datasets to a configurable maximum number of rows before computing drift.
    \end{itemize}
Such limits matter beyond runtime, because subsampling and truncation change the
statistical result itself (Section~\ref{subsubsec:execution-computation}).

\end{itemize}

\subsection{Implementation and API Characteristics}
\label{subsec:implementation-api-results}

In table~\ref{tab:api-implementation} we compare how the tools expose their detectors.

\begin{sidewaystable}
      \centering
      \caption{Implementation and API characteristics.}
      \label{tab:api-implementation}
      \scriptsize
      \renewcommand{\arraystretch}{1.2}
      \begin{tabularx}{\textwidth}{@{}>{\raggedright\arraybackslash}p{2.3cm}*{7}{>{\raggedright\arraybackslash}X}@{}}
            \toprule
            \tableheader{Characteristic} & \tableheader{River} & \tableheader{Frouros} & \tableheader{Alibi Detect} & \tableheader{Evidently} & \tableheader{NannyML} & \tableheader{Deepchecks} & \tableheader{popmon} \\
            \midrule
            Detector abstraction
            & Detector object, \texttt{update(x)}
            & Detector object; \texttt{fit} and \texttt{compare} (batch), \texttt{update} (streaming)
            & Detector object, \texttt{predict} on a batch; online: one instance per call
            & Report of metrics and presets, \texttt{run} on current and reference data
            & Calculator, \texttt{fit} on reference, \texttt{calculate} on analysis data
            & Check or suite, \texttt{run} on train and test datasets
            & Function or DataFrame accessor that builds a stability report; pipeline modules \\
            \midrule
            Configuration
            & Constructor arguments
            & Config objects and callbacks
            & Constructor arguments; TOML configuration files
            & Preset arguments per column or type
            & Constructor arguments; YAML for the CLI
            & Constructor arguments; condition methods
            & Settings object \\
            \midrule
            Incremental API
            & Yes
            & Yes (streaming detectors)
            & Yes (online detectors)
            & No
            & No
            & No
            & Partial (histogram stitching) \\
            \midrule
            Output
            & Drift and warning flags only
            & Status flags; statistic and $p$-value
            & Dictionary: verdict, $p$-value, distance, threshold
            & Snapshot as dictionary, JSON, or HTML; test pass/fail
            & Result object as DataFrame with alerts and thresholds
            & \texttt{CheckResult}: per-column scores and condition pass/fail
            & Datastore of profiles, comparisons, and traffic-light alerts \\
            \midrule
            Extensibility
            & Subclass detector base classes
            & Subclass base classes; custom callbacks
            & Custom preprocessing, kernels, and models
            & Register custom tests and metrics
            & Register custom methods and thresholds
            & Custom checks, conditions, and suites
            & Register custom comparisons and profiles \\
            \midrule
            Persistence
            & Pickle
            & Save/load utility
            & Save/load detector with configuration
            & Snapshots; workspace storage
            & Stored calculators; database writer
            & Results to JSON or HTML; reload from JSON
            & Datastore and histograms to JSON; HTML report \\
            \midrule
            Visualisation
            & None
            & None
            & None
            & HTML reports; monitoring UI
            & Plotly figures for every result
            & Plotly figures; HTML and notebook widgets
            & Self-contained HTML report with traffic lights \\
            \bottomrule
      \end{tabularx}
\end{sidewaystable}

\begin{itemize}
    \item \textbf{Detector abstraction}: The tools differ mainly in how they expose detectors. River, Frouros, and Alibi Detect follow a \emph{detector-object} style: an instance represents a single method, is configured when created, and returns a verdict each time it is called. This makes them a natural fit for embedding detectors directly in application code or processing data streams. In contrast, NannyML, Deepchecks, and popmon use \emph{reports}, \emph{calculators}, or \emph{checks}. A single call can evaluate many columns at once and returns a structured object containing statistics, thresholds, and alerts. This design is convenient for periodic analyses of complete datasets, but it does not provide an incremental API. popmon is a partial exception: a stored report can be extended with new time slots by stitching histograms, without recomputing earlier slots.

    \item \textbf{Outputs and thresholds}: The tools also differ considerably in what they return. River reports only Boolean drift and warning flags, without exposing the underlying test statistic. Frouros returns status flags and, for batch detectors, a statistic and an optional $p$-value. Alibi Detect returns a dictionary containing the verdict, $p$-value, distance, and threshold. Evidently, NannyML, and Deepchecks return per-column scores together with verdicts or alerts, and popmon returns per-slot statistics with traffic-light alerts. 
    The meaning of a threshold is not uniform either: it can represent a significance level for hypothesis tests (Alibi Detect, Frouros, and Evidently's tests), a distance cut-off (Evidently's distance-based detectors, with a default of 0.1 and Deepchecks's drift scores, with a default of 0.2"), a band derived from the variability of a statistic across reference chunks (NannyML or reference time slots (popmon, at four and seven standard deviations)), a target expected run time (Alibi Detect's online detectors), or a confidence parameter internal to the detector (ADWIN and the HDDM family). Because of these differences, comparing verdicts across tools is not straightforward. Each output must first be mapped to a common representation of the verdict, statistic, and detection time.

    \item \textbf{Implementation constraints}: Some detectors impose input requirements that are not inherent to the underlying method but still restrict their practical use. River's binary detectors (DDM, EDDM, FHDDM, and HDDM) accept only 0/1 inputs and fail when given unbounded real-valued signals. Alibi Detect's Fisher exact test detectors are limited to binary data. Evidently's Fisher exact test requires the reference and current samples to have the same length. Its G-test passes raw category counts to a goodness-of-fit routine that assumes equal totals, so it fails whenever the two samples differ in size. In practice, this makes both Evidently tests unusable in typical reference-versus-current settings. Several Alibi Detect detectors: the learned-kernel, classifier, spot-the-diff, and uncertainty detectors, also require the user to supply a model or kernel. As a result, their behaviour depends not only on the detector itself but also on this external component.
\end{itemize}

\subsection{Integration and Deployment Characteristics}
\label{subsec:integration-deployment-results}

\begin{sidewaystable}
      \centering
     \caption{Comparison of the tools' integration, deployment, and maintenance characteristics}
      \label{tab:api-integration}
      \scriptsize
      \renewcommand{\arraystretch}{1.2}
      \begin{tabularx}{\textwidth}{@{}>{\raggedright\arraybackslash}p{2.3cm}*{7}{>{\raggedright\arraybackslash}X}@{}}
            \toprule
            \tableheader{Characteristic} & \tableheader{River} & \tableheader{Frouros} & \tableheader{Alibi Detect} & \tableheader{Evidently} & \tableheader{NannyML} & \tableheader{Deepchecks} & \tableheader{popmon} \\
            \midrule
            Integration pattern
            & Embedded in adaptive learners; custom
            & Custom
            & Pipeline step; model serving (Seldon Core, KServe)
            & Pipeline step; self-hosted UI; Grafana example
            & Pipeline step via CLI and Docker; database export
            & Pipeline step (Airflow, CI/CD, pytest); Spark/Databricks guide
            & Pipeline step; Spark; export to Kibana or Grafana \\
            \midrule
            Commercial offering
            & None
            & None
            & Seldon commercial licence
            & Evidently Cloud
            & NannyML Cloud
            & Deepchecks commercial platform
            & None \\
            \midrule
            License
            & BSD-3-Clause
            & BSD-3-Clause
            & Business Source License 1.1\textsuperscript{\dag}
            & Apache 2.0
            & Apache 2.0
            & AGPL-3.0\textsuperscript{\ddag}
            & MIT \\
            \midrule
            Python versions
            & ${\geq}3.11$
            & ${\geq}3.9$
            & ${\geq}3.9$
            & ${\geq}3.10$
            & 3.9--3.12
            & 3.6--3.10
            & ${\geq}3.9$ \\
            \midrule
            Documentation
            & API reference; drift tutorial
            & API reference; 7 example notebooks
            & 16 method pages; 17 drift examples
            & External documentation site; cookbook
            & Tutorials; how-it-works pages
            & Docs site; 12 drift check examples
            & Docs site; 4 tutorial notebooks \\
            \midrule
            Tests and CI
            & 111 test files; GitHub Actions
            & 16 test files; CI and coverage
            & 103 test files; CI and coverage
            & 162 test files; GitHub Actions
            & 37 test files; GitHub Actions
            & 135 test files; CI and coverage
            & 32 test files; GitHub Actions \\
            \midrule
            GitHub stars / forks
            & 6.1k / 832
            & 260 / 20
            & 2.5k / 250
            & 7.9k / 943
            & 2.1k / 201
            & 4.0k / 301
            & 512 / 35 \\
            \midrule
            Contributors
            & 156
            & 5
            & 28
            & 97
            & 34
            & 50
            & 12 \\
            \midrule
            Commits / releases (12 months)
            & 307 / 7
            & 26 / 0
            & 12 / 1
            & 96 / 8
            & 0 / 0
            & 1 / 0
            & 1 / 1 \\
            \midrule
            Latest release
            & Aug 2026
            & Sep 2024
            & Dec 2025
            & Sep 2026
            & Jul 2025
            & Dec 2024
            & Jan 2026 \\
            \bottomrule
      \end{tabularx}
        \par\smallskip
  {\scriptsize \textsuperscript{\dag}Alibi Detect is distributed under the Business Source License 1.1
(BSL~1.1) from version~0.12.0 onward}
\end{sidewaystable}

Table~\ref{tab:api-integration} summarises the tools' integration capabilities, licensing, documentation, and maintenance activity, including GitHub metrics collected on beginning of October~2026 and commit and release activity over the preceding twelve months.

\begin{itemize}
    \item \textbf{Integration patterns}: All three integration patterns defined in
Section~\ref{subsec:tool-level-analysis} occur. River is the only tool whose
detectors are \emph{embedded}: its adaptive learners \citep{BifetAdaptive} use a drift detector
internally to replace or reset model components. These learners include the
Hoeffding adaptive trees, adaptive random forests, streaming random patches,
bagging and boosting ensembles \citep{BifetEnsemble}, and Adaptive Model Rules (AMRules) \citep{duarte2016adaptive}. 
Evidently, NannyML, and Alibi-Detect support the \emph{pipeline-step} pattern:
\begin{itemize}
      \item Evidently produces snapshots that a self-hosted monitoring UI or
            Grafana can consume \citep{evidently_selfhosting}.
      \item NannyML provides a command-line runner \citep{nannyml_integrations}, distributed as a Docker image,
            that writes results to files or a relational database.
      \item Alibi-Detect documents deployment within the Seldon Core and KServe
            model-serving platforms \citep{alibidetect_integrations}.
      \item Deepchecks documents running its suites as Airflow tasks, in CI/CD pipelines, and as pytest tests \citep{deepchecks-airflow}.
     \item popmon stores histograms and alerts that can be loaded into Kibana or Grafana for dashboards and alerting \citep{popmon-integration}.

\end{itemize}
Frouros follows the \emph{custom} pattern: users import and configure a
detector from the library and invoke it directly within their own
workflow, rather than relying on a dedicated MLOps integration component
\citep{frouros_ddm_example}.

    \item \textbf{Licensing and commercial editions}: River and Frouros are licensed under BSD-3-Clause, while Evidently and NannyML use Apache~2.0. 
    River and Frouros are licensed under BSD-3-Clause, Evidently and NannyML use Apache~2.0, and popmon uses MIT. Deepchecks is distributed under the copyleft GNU Affero General Public License v3 (AGPL-3.0), with an additional permission for linking with its commercial monitoring component. 

    Alibi Detect switched from Apache~2.0 to the Business Source License~1.1 in version~0.11.5 (January~2024). 
    This is a source-available rather than open-source licence: it restricts production use, allows it only for non-profit educational institutions, and otherwise requires a commercial licence. 
    Each release reverts to Apache~2.0 four years after publication. 
    This restriction matters for industrial adoption but is not apparent from the repository badge. 
    Moreover, Evidently no longer offers its Cloud product as SaaS; users can self-host the open-source Evidently Platform or use the library with other tools, although some platform features remain commercial.

    \item \textbf{Maintenance and community}: Maintenance activity varies more than functionality. River and Evidently are the most active and have the largest communities, with roughly one hundred to three hundred commits and seven to eight releases in the twelve months preceding the analysis. Alibi Detect shows little activity, with about a dozen commits and one release. Frouros offers the broadest algorithmic coverage but has the smallest community, with only five contributors, and has not released a new version since September~2024. NannyML has had no commits since its last release in July~2025. Deepchecks has a large community, with about 50 contributors, but almost no activity: one commit and no release in the twelve months preceding the analysis, and a last release in December~2024. popmon is small, with twelve contributors, one commit, and one release in the same period. All seven repositories use automated tests in continuous integration; Alibi Detect, Frouros, and Deepchecks also report test coverage.    

    \item \textbf{Documentation}: Documentation quality largely reflects each tool's scope. Alibi Detect provides dedicated pages for its drift detection methods, along with worked examples spanning different data modalities. NannyML explains the assumptions and limitations of its estimators in detail, including their inability to detect concept drift. Evidently maintains its documentation in a separate repository and is the most workflow-oriented. River offers a complete API reference but limited guidance on drift detection. Frouros includes an API reference, a conceptual guide, and example notebooks, but lacks visual reporting. Deepchecks documents each drift check with a worked example for tabular, text, or image data. popmon describes its comparisons, profiles, and reference types, and provides four tutorial notebooks.
\end{itemize}

\subsection{Cross-Tool Comparison}
\label{subsec:cross-tool-comparison}

\begin{table}[htpb]
      \centering
        \caption{Comparison of the seven tools based on the taxonomy in
        Table~\ref{tab:taxonomy-heatmap} and the results presented in
        Tables~\ref{tab:data-execution}, \ref{tab:api-implementation},
        and~\ref{tab:api-integration}.}
      \label{tab:executive_summary}
      \footnotesize
      \renewcommand{\arraystretch}{1.10}
      \begin{tabularx}{\textwidth}{@{}>{\raggedright\arraybackslash}p{1.7cm}*{7}{>{\raggedright\arraybackslash}X}@{}}
            \toprule
            \tableheader{Dimension} & \tableheader{River} & \tableheader{Frouros} & \tableheader{Alibi Detect} & \tableheader{Evidently} & \tableheader{NannyML} & \tableheader{D.checks} & \tableheader{popmon} \\
            \midrule
            Algorithmic coverage
            & Narrow; sequential and error-based
            & Broad; statistical, distance, sequential, error-based
            & Moderate count, widest family diversity
            & Broad; univariate tests and distances
            & Narrow; univariate plus two multivariate
            & Narrow; four univariate scores plus domain classifiers
            & Narrow; histogram comparisons and control-chart alerts \\
            \midrule
            Drift targets
            & Concept (error stream); covariate via generic signal
            & Covariate, concept
            & Covariate, model output; concept partly
            & Covariate, prior, model output
            & Covariate, model output; performance estimation
            & Covariate, prior, model output; feature--label relation
            & Covariate; prior and model output via columns \\
            \midrule
            Execution
            & Streaming
            & Batch and streaming
            & Batch and online
            & Batch
            & Chunked batch
            & Batch
            & Batch per time slot \\
            \midrule
            Data scope
            & Univariate signal
            & Numerical tabular
            & Multi-modal
            & Mixed tabular, text, embeddings
            & Mixed tabular
            & Mixed tabular, text, images
            & Mixed tabular \\
            \midrule
            API style
            & Detector object
            & Detector object
            & Detector object
            & Report
            & Calculator
            & Check / suite
            & Report \\
            \midrule
            Integration
            & Embedded
            & Custom
            & Serving platforms
            & Pipeline and UI
            & Pipeline, CLI, database
            & Pipeline, CI/CD
            & Pipeline, Spark, dashboards \\
            \midrule
            Sustainability
            & Active; large community
            & Low activity; small community
            & Low activity; restrictive licence
            & Active; large community
            & Inactive since Jul 2025
            & Inactive since Dec 2024
            & Low activity; small community \\
            \bottomrule
      \end{tabularx}
\end{table}

Table~\ref{tab:executive_summary} brings together the main findings from the
previous sections. It shows how the seven tools differ in their detection
methods, supported data types, execution modes, and integration options.

The aim is not to identify a single best tool, but to show what each tool
can and cannot do.
One clear finding is that none of the tools covers every aspect of drift
detection considered in this study. The differences are not limited to the
number of available algorithms; the tools also vary in the types of drift
they detect, the data they accept, and how they can be used in practice.

River and Frouros are the more suitable options when drift needs to be
detected continuously from a stream of data. Both support supervised
concept-drift detection, although their available methods differ. 
Evidently, NannyML, Deepchecks, and popmon focus on analysing batches of 
data and presenting the results through reports and other monitoring features. 
Deepchecks places label and prediction drift checks inside a broader model-validation 
workflow, and popmon suits monitoring the stability of a dataset across successive time periods.
Alibi Detect covers a broader range of data types and includes model-based detection
methods. These differences matter when choosing a tool for a particular
application. For example, a system that needs both continuous error
monitoring and regular reports on changes in input data may need to use
River or Frouros alongside Evidently, NannyML or popmon.

The comparison also shows that having more detection methods does not
necessarily make a tool easier to use in a real application. Frouros
offers a broad selection of algorithms, but provides fewer built-in
features for reporting and integration. Its recent development activity
is also limited. Evidently, NannyML, Deepchecks, and popmon offer more support 
for reporting and integration into existing workflows, but none provides 
the same combination of streaming execution and concept-drift detection. 
Deepchecks and popmon also show that adoption does not imply maintenance: 
both have had little development activity in the past year.
River is another option for streaming applications, with an active community and
established support for continuous monitoring. Its methods, however, are
more limited in the types of signals they cover. The choice therefore
depends not only on the detection method itself, but also on how the tool
will be used and maintained.

Another issue is that methods with the same name do not always work in
the same way. They may differ in how they handle multiple features,
normalise data, correct for multiple statistical tests, or determine when
drift has occurred. These details can affect the results even when two
tools appear to implement the same method. There is also a distinction
between detecting changes in a monitored signal and detecting changes
in the underlying relationship between inputs and targets. A detector
classified as a concept-drift method may monitor an error stream without
directly examining that relationship. In addition, some documented tests
fail on ordinary inputs, raising questions about how reliably certain
methods can be used.

The taxonomy helps identify these differences, but it does not show
whether they lead to different detection results on the same data.
That requires testing the methods under consistent conditions. 
Future benchmarks should be structured along the proposed taxonomy, 
organising detectors by detection target, detection requirements, 
method family, data compatibility and execution mode, and should evaluate 
the detectors as implemented in each library rather than through re-implementations.

\section{Discussion and Limitations}
\label{sec:discussion}

Section~\ref{sec:results} presented the capabilities of each tool. Here, we
discuss the main gaps revealed by the taxonomy, differences in implementation,
and the limitations of our analysis.

\begin{itemize}
    \item \textbf{Coverage Gaps exposed by the Taxonomy}: The taxonomy demonstrates uneven detector coverage. Most of the 105 detectors are label-agnostic batch tests comparing two samples of $P(X)$, typically feature by feature. In contrast, twelve of the thirteen label-dependent detectors monitor binary error streams and appear in only two tools. The remaining one, Deepchecks's predictive power score change, compares per-feature predictive power in batch. Among the analysed open-source releases, we found no detector exposed specifically for prior drift as a distinct detection target; instead, prior drift can be monitored through generic categorical tests applied to the label column in tools that support such comparisons. Only one tool supports label-free performance estimation, leaving production settings with delayed or unavailable labels comparatively underserved.

Coverage is further constrained when multiple requirements must be met. Only three streaming detectors are multivariate, and all require continuous features. Apart from the binary Fisher exact test, no streaming detector handles categorical data, and model-based detectors exist only in batch mode. Thus, these findings indicate that none of the analysed open-source tools natively supports label-free monitoring of mixed-type data streams. Such gaps become visible only when tools are assessed jointly across detection target, label requirements, data compatibility, and execution mode, rather than being compared solely by the number of implemented algorithms.

    \item \textbf{Terminology, Implementation, and Evaluation}: Inconsistent terminology also affects software implementations (Section~\ref{subsec:algorithmic-coverage-results}). Sequential detectors are often grouped under concept drift, although they can monitor arbitrary input signals; the detection target depends on the supplied data, not the module used. Users may therefore report ``no concept drift'' after monitoring only input features.
    
    Implementation differences further complicate comparisons. Detectors with the same name may differ in dimensionality, normalisation, multiple-testing correction, and thresholds, and their outputs range from Boolean flags to per-column statistics. Tools may thus disagree on the same data without either being incorrect. Comparisons should report the monitored signal, decision rule, and tool version; a benchmark should map outputs to a common representation of verdict, statistic, and detection time.
    
    Professionals should choose detectors based on monitoring requirements rather than tool availability. Label availability and timing determine the detectable drift types, while the detection target, data properties, and execution mode guide further choices. Practical factors also matter: changes to Alibi Detect's licence, Deepchecks's copyleft licence, and the maintenance status of NannyML and Deepchecks show.

    \item \textbf{Limitations}: There are some limitations to this study. 
    First, the report provides a snapshot of the default branches and releases available in October 2026.
    As tools evolve and some become unmaintained, the figures may become out
    of date. This inventory will allow for future updates.
    Second, we consider only seven Python tools and ignore commercial features,
    which could potentially underestimate the capabilities available to paying
    users.
    Third, counting detectors is not easy. Clearly, Evidently separates individual
    test runs, but one instance of an Alibi Detect class could support several
    data types after preprocessing. Hence, the numbers in Table~\ref{tab:taxonomy-heatmap}
    represent coverage for each tool and do not constitute basis for ranking.
    The taxonomy was also created manually from code and documentation.
    While our rules are defined in Section~\ref{subsec:tool-method-mapping},
    some cases require judgement and were not confirmed by the tool
    developers.
    
    Finally, this study concerns capabilities, not performance. We have not made comparisons in
    terms of accuracy, detection latency, or cost. Furthermore,
    metrics such as stars and commits are just proxies for project
    sustainability. To test these aspects in detail requires controlled
    experiments with common datasets, which we might be performed in a future benchmark solution.

\end{itemize}

\section{Conclusion}
\label{sec:conclusion}

This paper connects formal definitions of drift with the software tools professionals use to detect it. We proposed a multidimensional taxonomy that characterises drift detection methods by their detection target, defined explicitly as covariate drift ($P(X)$), prior drift ($P(y)$), or concept drift ($P(y \mid X)$); the information they require at monitoring time; their algorithmic family; their data compatibility; and their execution characteristics. Applying this taxonomy to River, Frouros, Alibi Detect, Evidently, NannyML, Deepchecks and popmon produced an inventory of 105~detectors implementing 59~distinct methods, structured so that it can be updated and extended as the tools evolve.

The analysis shows that coverage across the ecosystem is uneven. Most detectors are label-agnostic, univariate batch tests of covariate drift: 79 of the 105~detectors target $P(X)$ without requiring labels or model outputs, and 81 analyse one feature or signal at a time. Supervised concept-drift detection is available in only two tools, River and Frouros, and is restricted to monitoring prediction-error streams rather than the conditional distribution $P(y \mid X)$ itself. No tool implements a method designed specifically for prior drift, and only Evidently and Deepchecks offers a dedicated interface for the label distribution. Label-free performance estimation is provided by a single tool, and none of the analysed tools natively supports label-free monitoring of mixed-type data streams. Overlap between tools is limited, with 36 of the 59~methods implemented by only one tool. Moreover, methods that share a name can differ in dimensionality, normalisation, multiple-testing correction, and decision rule, so identical method names do not guarantee comparable verdicts. Finally, the number of implemented detectors is a poor proxy for practical suitability: reporting, integration, licensing, and maintenance activity vary substantially and can determine whether a tool is appropriate independently of its algorithmic coverage.

These findings have direct practical implications. Tool selection should begin with the monitoring requirements rather than with the catalogue of available algorithms. In particular, whether labels are available, and with what delay, determines which drift types can be detected at all; data characteristics and execution mode then narrow the choice further. When drift detection results are reported or compared, the final verdict alone is insufficient. The monitored signal, the decision rule and its configuration, and the tool version should accompany every result to make it interpretable and reproducible.

Several directions remain for future work. The inventory should be extended to further tools, including non-Python stream-mining systems and commercial monitoring platforms. The coverage gaps identified here point to needed methodological and software developments, notably label-free streaming detectors for mixed-type data and explicit support for prior-drift detection. Terminology in tool documentation should also separate the detection target from the execution mode, so that sequential detectors applied to input features are not mistaken for concept-drift monitoring. Most importantly, this study characterises capabilities rather than behaviour. Determining whether the implementation differences identified here lead to different detection outcomes on the same data requires controlled experiments under standardised conditions, which might be addressed in future benchmarking solutions. Together, the taxonomy and the detector inventory provide a common basis for selecting drift detection tools, describing their capabilities consistently, and making drift detection results more comparable and reproducible.

\begin{appendices}

\section{Detector Inventory}
\label{app:detector-inventory}

Table~\ref{tab:detector-inventory} lists every detector counted in Section~\ref{sec:results}.


\begingroup
\tiny
\setlength{\tabcolsep}{2.5pt}
\renewcommand{\arraystretch}{1.05}
\begin{longtable}{@{}>{\raggedright\arraybackslash}p{3.0cm}>{\raggedright\arraybackslash}p{1.15cm}>{\raggedright\arraybackslash}p{0.8cm}cc>{\raggedright\arraybackslash}p{0.7cm}ccccccc@{}}
\caption{Inventory of drift detectors across the seven open-source tools, with methods normalised to common names}
\label{tab:detector-inventory}\\
\toprule
\tableheader{Method} & \tableheader{Family} & \tableheader{Target} & \tableheader{Lab.} & \tableheader{Dim.} & \tableheader{Type} & \tableheader{Riv.} & \tableheader{Fro.} & \tableheader{Ali.} & \tableheader{Evi.} & \tableheader{Nan.} & \tableheader{Dee.} & \tableheader{Pop.} \\
\midrule
\endfirsthead
\multicolumn{13}{@{}l}{\textit{Table~\ref{tab:detector-inventory} continued}}\\
\toprule
\tableheader{Method} & \tableheader{Family} & \tableheader{Target} & \tableheader{Lab.} & \tableheader{Dim.} & \tableheader{Type} & \tableheader{Riv.} & \tableheader{Fro.} & \tableheader{Ali.} & \tableheader{Evi.} & \tableheader{Nan.} & \tableheader{Dee.} & \tableheader{Pop.} \\
\midrule
\endhead
\bottomrule
\endfoot
\multicolumn{13}{@{}l}{\textit{Statistical test}} \\
Anderson-Darling Test (AD) \cite{scholz1987k} & STAT & $P(X)$ & N & U & num & -- & B & -- & B & -- & -- & -- \\
Baumgartner-Weiss-Schindler Test (BWS) \cite{Baumgartner_98} & STAT & $P(X)$ & N & U & num & -- & B & -- & -- & -- & -- & -- \\
Chi-square Test \cite{Pearson1992} & STAT & $P(X)$ & N & U & cat, num & -- & B & B & B & B & -- & B \\
Cramer-von Mises Test (CvM) \cite{cramer1928composition} & STAT, WIN & $P(X)$ & N & U & num & -- & B & B/S & B & -- & -- & -- \\
Epps-Singleton Test (ES) \cite{Epps1986AnOT} & STAT & $P(X)$ & N & U & num & -- & -- & -- & B & -- & -- & -- \\
Fisher's Exact Test (FET) \cite{fisher} & STAT, WIN & $P(X)$, signal & N/S & U & bin & -- & -- & B/S & B & -- & -- & -- \\
G-Test \cite{Gtest} & STAT & $P(X)$ & N & U & cat & -- & -- & -- & B & -- & -- & -- \\
Incremental Kolmogorov-Smirnov Test (IKS) \cite{dos2016fast} & STAT & $P(X)$ & N & U & num & -- & S & -- & -- & -- & -- & -- \\
Kolmogorov-Smirnov Test (KS) \cite{kolmogorov1951} & STAT & $P(X)$ & N & U & num & -- & B & B & B & B & B & B \\
Kuiper Test \cite{Kuiper1960TestsCR} & STAT & $P(X)$ & N & U & num & -- & B & -- & -- & -- & -- & -- \\
Mann-Whitney U Test (MWU) \cite{Mann1947OnAT} & STAT & $P(X)$ & N & U & num & -- & B & -- & B & -- & -- & -- \\
Mixed-type tabular (KS + Chi-square) \cite{Sangam2018} & STAT, COMP & $P(X)$ & N & U & cat, num & -- & -- & B & -- & -- & -- & -- \\
Profile pull (control chart) \cite{popmon} & STAT & $P(X)$ & N & U & cat, num & -- & -- & -- & -- & -- & -- & B \\
t-Test \cite{students_t_test} & STAT & $P(X)$ & N & U & num & -- & -- & -- & B & -- & -- & -- \\
Welch t-Test \cite{welch1947generalization} & STAT & $P(X)$ & N & U & num & -- & B & -- & -- & -- & -- & -- \\
Z-test for proportions \cite{casella2002statistical} & STAT & $P(X)$ & N & U & bin & -- & -- & -- & B & -- & -- & -- \\
\addlinespace
\multicolumn{13}{@{}l}{\textit{Distance / divergence}} \\
Bhattacharyya Distance \cite{bhattacharyya1946measure} & DIST & $P(X)$ & N & M & num & -- & B & -- & -- & -- & -- & -- \\
Context-aware MMD \cite{cobb2022context} & DIST & $P(X)$ & N & M & num & -- & -- & B & -- & -- & -- & -- \\
Cramer's V \cite{cramer} & STAT, DIST & $P(X)$ & N & U & cat & -- & -- & -- & -- & -- & B & -- \\
Earth Mover's / Wasserstein Distance \cite{vaserstein1969markov,Rubner2000} & DIST & $P(X)$ & N & U & num & -- & B & -- & B & B & B & -- \\
Embedding distance \cite{evidentlyEmbDistance} & DIST & $P(X)$ & N & M & emb & -- & -- & -- & B & -- & -- & -- \\
Embedding MMD \cite{gretton2012kernel} & DIST & $P(X)$ & N & M & emb & -- & -- & -- & B & -- & -- & -- \\
Energy Distance \cite{szekely2013energy} & DIST & $P(X)$ & N & U & num & -- & B & -- & B & -- & -- & -- \\
Hellinger Distance \cite{Hdlinger1909} & DIST & $P(X)$ & N & U & cat, num & -- & B & -- & B & B & -- & -- \\
Histogram Intersection (normalised complement) \cite{swain1991color} & DIST & $P(X)$ & N & U & num & -- & B & -- & -- & -- & -- & -- \\
Jensen-Shannon Divergence \cite{lin1991divergence} & DIST & $P(X)$ & N & U & cat, num & -- & B & -- & B & B & -- & B \\
Kullback-Leibler Divergence \cite{kullback1951information} & DIST & $P(X)$ & N & U & cat, num & -- & B & -- & B & -- & -- & -- \\
L-infinity Distance \cite{rudin1991functional} & DIST & $P(X)$ & N & U & cat, num & -- & -- & -- & -- & B & -- & B \\
Learned-kernel MMD \cite{liu2021learningkernel}& DIST, MODEL & $P(X)$ & N & M & num & -- & -- & B & -- & -- & -- & -- \\
Least-Squares Density Difference (LSDD) \cite{sugiyama2013density} & DIST, WIN & $P(X)$ & N & M & num & -- & -- & B/S & -- & -- & -- & -- \\
Maximum Mean Discrepancy (MMD) \cite{gretton2012kernel} & DIST, WIN & $P(X)$ & N & U/M & num & -- & B/S & B/S & B & -- & -- & -- \\
Pearson correlation of 2D histograms \cite{brugman2022popmon} & DIST & $P(X)$ & N & M & cat, num & -- & -- & -- & -- & -- & -- & B \\
Population Stability Index (PSI) \cite{wu2010enterprise} & DIST & $P(X)$ & N & U & cat, num & -- & B & -- & B & -- & B & B \\
Total Variation Distance (TVD) \cite{scheffe1947useful} & DIST & $P(X)$ & N & U & cat & -- & -- & -- & B & -- & -- & -- \\
\addlinespace
\multicolumn{13}{@{}l}{\textit{Sequential change detection}} \\
Bayesian Online Change Detection (BOCD) \cite{adams2007bayesian} & SEQ & signal & S & U & num & -- & S & -- & -- & -- & -- & -- \\
Cumulative Sum (CUSUM) \cite{Page1954} & SEQ & signal & S & U & num & -- & S & -- & -- & -- & -- & -- \\
Geometric Moving Average (GMA) \cite{Geometric_det} & SEQ & signal & S & U & num & -- & S & -- & -- & -- & -- & -- \\
Page-Hinkley Test (PH) \cite{Page1954} & SEQ & signal & S & U & num & S & S & -- & -- & -- & -- & -- \\
\addlinespace
\multicolumn{13}{@{}l}{\textit{Window-based}} \\
Adaptive Windowing (ADWIN) \cite{Bifet2007} & SEQ, WIN & signal & S & U & num & S & S & -- & -- & -- & -- & -- \\
Kolmogorov-Smirnov Windowing (KSWIN) \cite{RAAB2020_kswin} & STAT, WIN & signal & S & U & num & S & S & -- & -- & -- & -- & -- \\
\addlinespace
\multicolumn{13}{@{}l}{\textit{Performance / error-based}} \\
Drift Detection Method (DDM) \cite{Gama2004Learning} & PERF & error & Y & U & 0/1 & S & S & -- & -- & -- & -- & -- \\
Early Drift Detection Method (EDDM) \cite{Baena2005EarlyDD} & PERF & error & Y & U & 0/1 & S & S & -- & -- & -- & -- & -- \\
EWMA for Concept Drift Detection (ECDD-WT) \cite{ROSS2012_exp} & PERF & error & Y & U & 0/1 & -- & S & -- & -- & -- & -- & -- \\
Fast Hoeffding Drift Detection Method (FHDDM) \cite{Pesaranghader2016FastHD} & WIN, PERF & error & Y & U & 0/1 & S & -- & -- & -- & -- & -- & -- \\
HDDM with A-test (HDDM-A) \cite{frias2015} & PERF & error & Y & U & 0/1 & S & S & -- & -- & -- & -- & -- \\
HDDM with W-test (HDDM-W) \cite{frias2015} & PERF & error & Y & U & 0/1 & S & S & -- & -- & -- & -- & -- \\
Reactive Drift Detection Method (RDDM) \cite{BARROS2017} & PERF & error & Y & U & 0/1 & -- & S & -- & -- & -- & -- & -- \\
Statistical Test of Equal Proportions (STEPD) \cite{Nishida2007} & STAT, WIN, PERF & error & Y & U & 0/1 & -- & S & -- & -- & -- & -- & -- \\
\addlinespace
\multicolumn{13}{@{}l}{\textit{Model-based}} \\
Classifier uncertainty drift \cite{alibiModelUncertainty} & STAT, MODEL & $\hat{y}$ & N & U & num & -- & -- & B & -- & -- & -- & -- \\
Domain classifier \cite{lopezpaz2018classifier} & MODEL & $P(X)$ & N & M & cat, num & -- & -- & B & -- & B & B & -- \\
Embedding domain classifier \cite{evidentlyEmbeddingDrift} & MODEL & $P(X)$ & N & M & emb & -- & -- & -- & B & -- & B & -- \\

PCA reconstruction error \cite{nannymlPcaDrift} & MODEL & $P(X)$ & N & M & cat, num & -- & -- & -- & -- & B & -- & -- \\
Predictive Power Score change (PPS) \cite{deepchecksPpsChange} & MODEL & $y$--$X$ & Y & U & cat, num & -- & -- & -- & -- & -- & B & -- \\

Regressor uncertainty drift \cite{alibiModelUncertainty} & STAT, MODEL & $\hat{y}$ & N & U & num & -- & -- & B & -- & -- & -- & -- \\

Spot-the-diff (interpretable classifier) \cite{alibiSpotTheDiff} & DIST, MODEL & $P(X)$ & N & M & num & -- & -- & B & -- & -- & -- & -- \\

Text domain classifier (absolute) \cite{evidentlyDriftParameters} & MODEL & $P(X)$ & N & M & text & -- & -- & -- & B & -- & -- & -- \\

Text domain classifier (percentile) \cite{evidentlyDriftParameters} & MODEL & $P(X)$ & N & M & text & -- & -- & -- & B & -- & -- & -- \\

\addlinespace
\multicolumn{13}{@{}l}{\textit{Composite / ensemble}} \\ Dataset drift (share of drifted columns) \cite{evidentlyDriftAlgorithm} & COMP & $P(X)$ & N & M & cat, num & -- & -- & -- & B & -- & -- & -- \\

Embedding share of drifted components \cite{evidentlyEmbeddingDrift} & STAT, COMP & $P(X)$ & N & M & emb & -- & -- & -- & B & -- & -- & -- \\
\addlinespace
\end{longtable}
\endgroup

It is an inventory that records, for each detector, its API name, normalised method, execution mode (B: batch, S: streaming), detection target ($P(X)$: feature distribution; signal: user-supplied univariate stream; error: 0/1 prediction-error stream), label (N: not required, Y: required, S: signal-dependent) and model-output ($\hat{y}$: model outputs) requirements, algorithmic families, data structure (U: univariate, M: multivariate), and supported data types.

\end{appendices}

\section*{Declarations}

\bmhead{Funding}
This work is funded by the European Union through the Horizon Europe EOSC-ARENA project (grant 101292597) and AI4EOSC project (grant 101058593).

\bmhead{Declaration of Competing Interest}
A.L.G. is a co-author of Frouros, one of the open-source tools analysed in this study. A.L.G. has not
participated in the final classification of tools. The classification
of Frouros was independently reviewed by the remaining authors, and they
declare no known competing financial interests or personal relationships
that could have appeared to influence the work reported in this paper.

\bmhead{Author Contribution}
L.B.:
Conceptualization,
Formal Analysis,
Methodology,
Investigation,
Project Administration,
Validation,
Visualization,
Writing - Original Draft,
Writing — Review and Editing,

B.E.S.:
Conceptualization,
Methodology,
Investigation,
Writing - Original Draft,
Writing — Review and Editing,

V.K.:
Formal Analysis,
Investigation,
Project Administration,
Validation,
Writing — Review and Editing.

K.A.:
Formal Analysis,
Investigation,
Project Administration,
Validation,
Writing — Review and Editing.

L.D.:
Formal Analysis,
Investigation,
Project Administration,
Validation,
Writing — Review and Editing.

J.S.P.D.:
Formal Analysis,
Investigation,
Methodology,
Validation,
Writing — Review and Editing.

I.H.:
Formal Analysis,
Investigation,
Methodology,
Validation,
Writing — Review and Editing.

G.N.:
Conceptualization,
Investigation,
Supervision,
Validation,
Writing — Review and Editing.

A.C.: 
    Formal Analysis, 
    Validation,
    Writing — Review and Editing.
    
V.T.:
    Investigation, 
    Validation,
    Writing — Review and Editing.
    
G.M.:
    Methodology, 
    Investigation, 
    Supervision,
    Validation,
    Writing - Original Draft,
    Writing — Review and Editing.
    
A.L.G.:
Conceptualization,
Supervision,
Validation,
Writing — Review and Editing.
All authors read and approved the manuscript.

\bmhead{Data availability}
All data and supplementary materials supporting this study are available in 
the associated GitHub repository: https://github.com/lisanaberberi/drift-detection-taxonomy.

\bmhead{Declaration}
During the preparation of this manuscript, the authors used GPT-6\citep{openai2026-gpt} to improve grammar, spelling, and readability. Claude Opus 5.5\citep{anthropic2026-opus} was also used to generate \LaTeX{} tables from data provided in Excel files using python scripts. The authors reviewed and edited the generated content as needed and take full responsibility for the final publication.

\clearpage
\phantomsection  
\addcontentsline{toc}{section}{References}
\bibliography{drift-references}

\end{document}